\documentclass[11pt]{article}

\usepackage{acl}

\usepackage{times}
\usepackage{latexsym}

\usepackage[T1]{fontenc}

\usepackage[utf8]{inputenc}

\usepackage{microtype}

\usepackage{inconsolata}

\usepackage{graphicx}
\usepackage{tikz}
\usetikzlibrary{positioning,arrows.meta,calc}
\usepackage[table]{xcolor}
\usepackage{times}
\usepackage{latexsym}
\usepackage[skip=2pt]{caption}
\usepackage[hang,flushmargin]{footmisc}
\usepackage{amssymb}
\usepackage{booktabs}
\usepackage{multirow}
\usepackage{xcolor}
\usepackage{tcolorbox}
\usepackage{lipsum}
\usepackage{amsmath}
\usepackage{subcaption}
\usepackage{soul}
\usepackage[normalem]{ulem}
\usepackage[table]{xcolor}
\usepackage{colortbl}
\usepackage{hhline}
\usepackage{makecell}
\usepackage{multirow}
\usepackage{array}
\usepackage{tabularx}
\usepackage[linesnumbered, ruled, vlined]{algorithm2e}

\title{D-ACR: Dialogue-Aware Context Retrieval for Long-Term Conversational Memory}

\author{
  Nayoung Choi
  \\
  Computer Science
  \\
  Emory University
  \\
  Atlanta, Georgia, USA
  \\
  \texttt{\small{nayoung.choi@emory.edu}}
  \And
  Jonathan Zhang
  \\
  Computer Science
  \\
  Emory University
  \\
  Atlanta, Georgia, USA
  \\
  \texttt{\small{jonathan.zhang2@emory.edu}}
  \And
  Jinho D. Choi
  \\
  Computer Science
  \\
  Emory University
  \\
  Atlanta, Georgia, USA
  \\
  \texttt{\small{jinho.choi@emory.edu}}
}

\begin{document}
\maketitle
\begin{abstract}
AI assistants now accumulate conversation history spanning days, months, or years, making retrieval of past context essential for grounded responses. Users may seek specific details from prior interactions, either explicitly through history search or implicitly during ongoing conversations. Unlike typical document retrieval in RAG settings, dialogue history forms a coherent sequential discourse in which the meaning of an utterance depends on its surrounding context. Existing approaches construct dialogue retrieval units through segmentation, summarization, or hybrid memory construction, but these units are constructed offline and therefore cannot adapt to the information needs expressed by the current query. We propose \textbf{D-ACR} (\textbf{D}ialogue\textbf{-A}ware \textbf{C}ontext \textbf{R}etrieval), which dynamically identifies relevant segments at query time via \textsc{KadaneDial}, our adaptation of Kadane's maximum-subarray algorithm to the dialogue domain. Across four conversational memory benchmarks and four backbone LLMs, D-ACR achieves the highest retrieval hit and recall while retrieving fewer turns than other strong methods, and maintains stable performance regardless of the backbone LLM.
\end{abstract}

\section{Introduction}
AI assistants such as ChatGPT \cite{openai_gpt4_2023} and Claude \cite{anthropic2024claude} have become integral to users' daily workflows, enabling open-domain conversations that accumulate over days, months, or years. As this conversational history grows, it becomes a rich repository of shared context, established knowledge, and prior decisions. Two usage patterns emerge from this accumulation. First, users explicitly search their conversation history through dedicated search interfaces now offered by major AI assistants to locate a past exchange. Second, users pose a question during an ongoing conversation that assumes shared context from a past conversation, with no explicit retrieval intent. While dialogue histories can be summarized into user profiles and persistent memories \cite{10.1609/aaai.v38i17.29946, xu2025amem, park-etal-2026-learning, wang-etal-2026-memory}, users may still need access to specific details from past conversations that are not captured in such high-level summaries.

However, retrieving such details from dialogue history presents unique challenges. In contrast to typical Retrieval-Augmented Generation (RAG) settings \cite{3495724.3496517}, where retrieval is performed over independent documents or passages, dialogue history forms a coherent sequential discourse in which the meaning of an utterance often depends on surrounding context \cite{grosz-sidner-1986-attention}. Consequently, defining appropriate retrieval units is itself non-trivial. Prior work has typically relied on natural dialogue units such as turns or sessions, or proposed various forms of memory construction over past dialogue, including segmentation, summarization, and hybrid approaches~\cite{maharana2024locomo, lu2023memochattuningllmsuse, yuan-etal-2025-personalized, pan2025secom}, to better capture meaning across turns. However, despite their differences, these approaches construct memory offline and the resulting retrieval units cannot adapt to the information needs of the current query, splitting or discarding evidence that a later query requires.

\begin{figure*}[htp!]
    \centering
    \includegraphics[width=1.0\linewidth]{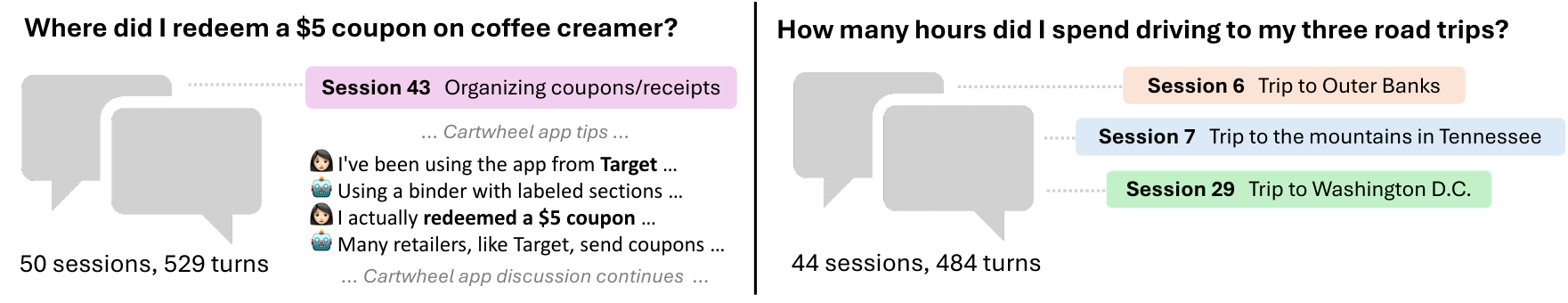}
    \vspace{-0.3cm}
    \caption{Two retrieval scenarios in dialogue history, illustrated with examples from LongMemEval \cite{wu2024longmemeval}. \textbf{(Left)} The relevant context for the query \textit{``Where did I redeem a \$5 coupon on coffee creamer?''} is contained in a span of four turns within Session~43. A single turn alone is insufficient, and the additional context must be retrieved from the surrounding turns within the span to answer the question. \textbf{(Right)} The answer to the query \textit{``How many hours did I spend driving to my three road trips?''} requires evidence from three non-adjacent sessions (Sessions~6, 7, and 29). Effective retrieval must identify contiguous dialogue spans that preserve local context, while also aggregating evidence across multiple sessions when necessary.}
    \label{fig:motivation}
    \vspace{-0.4cm}
\end{figure*}

We introduce \textbf{D-ACR} (\textbf{D}ialogue\textbf{-A}ware \textbf{C}ontext \textbf{R}etrieval), a method that dynamically retrieves query-conditioned segments from dialogue history while preserving their surrounding context (Figure~\ref{fig:motivation}). Given the current user query, D-ACR scores all prior turns by their relevance to the query, then identifies contiguous spans of sustained relevance via \textsc{KadaneDial}, our adaptation of Kadane's max-subarray algorithm~\cite{10.1145/358234.381162} to the dialogue domain. Because segmentation is query-conditioned, the same dialogue history may yield different segments for different queries. Two spans split by an offline segmentation method may merge when the current query spans both, or a single coarse segment may yield finer-grained context when the query demands only part of it. We evaluate D-ACR on four conversational memory benchmarks against other memory construction methods that differ in how they define and construct memory units, across closed- and open-source LLMs. Our contributions can be summarized as follows:
\vspace{-0.3cm}
\begin{itemize}
\setlength\itemsep{-0.2cm}
    \item We investigate retrieval unit design for conversational memory, showing how different memory construction strategies affect the ability to recover relevant dialogue context.
    \item We present \textsc{KadaneDial}, an algorithm that identifies coherent dialogue segments on-demand by adapting Kadane's max-subarray algorithm to the dialogue domain.
    \item We provide comprehensive evaluations on four benchmarks across four LLMs and analyze how query-conditioned segmentation improves retrieval and downstream answer quality in long-term conversations.
\end{itemize}

\section{Related work}
\vspace{-0.15cm}
\paragraph{Retrieval-Augmented Generation}
Retrieval-augmented generation~\cite{3495724.3496517} augments language model
generation by retrieving relevant passages from an external corpus. Sparse retrieval methods such as BM25~\cite{10.1561/1500000019} and dense retrieval methods~\cite{izacard2022contriever, chen-etal-2024-m3} have been widely applied to document corpora, where each passage is an independent unit with self-contained meaning. When applied to dialogue history, these methods retrieve the top-$k$ turns most similar to the query \cite{wu2024longmemeval, maharana2024locomo}. However, a single dialogue turn rarely carries sufficient context on its own, as retrieving it in isolation strips away the discourse context needed to interpret it.

\vspace{-0.15cm}
\paragraph{Long-term Conversational Memory}
To support retrieval over accumulated dialogue history, prior work has proposed various forms of memory construction. Summarization-based methods compress dialogue history into concise memory units~\cite{yuan-etal-2025-personalized, 10.1007/978-981-95-4158-4_12}, while segmentation-based methods partition conversations into topical segments, and retrieve at the segment level~\cite{pan2025secom}. Hybrid approaches combine both strategies~\cite{lu2023memochattuningllmsuse}. Despite their differences, all of these methods fix retrieval units before the query is known, so neither the boundaries nor the summaries can be optimal for the query they must later serve.

\vspace{-0.15cm}
\paragraph{Conversational Memory Benchmarks}
Several benchmarks have been proposed to evaluate conversational memory. LoCoMo~\cite{maharana2024locomo} consists of long-term dialogues spanning up to 32 sessions, averaging 600 turns per dialogue, covering question answering, event summarization, and multimodal generation. LongMemEval~\cite{wu2024longmemeval} features dialogues spanning up to 57 sessions with about 500 turns, evaluating five core memory abilities: information extraction, multi-session reasoning, temporal reasoning, knowledge updates, and abstention. Long-MT-Bench+~\cite{pan2025secom} reconstructs MT-Bench+~\cite{lu2023memochattuningllmsuse} into longer conversations by merging consecutive sessions into averaging 130 turns, forming multi-topic dialogues with evaluation questions. SCM4LLMs~\cite{10.1007/978-981-95-4158-4_12} provides dialogues averaging 130 turns across long-term dialogue, book, and meeting summarization tasks.

\section{Method}
D-ACR treats dialogue history not as a bag of independent turns, but as a sequential discourse where meaning emerges from context. To operationalize this, D-ACR scores all prior dialogue against the current query and identifies contiguous spans of sustained relevance. Given the current user query at turn $n$, denoted as $q_n$, the dialogue history is represented as $\mathbf{H} = [h_1, h_2, \ldots, h_{n-1}]$, where each $h_k$ is a dialogue turn consisting of a user–agent turn pair $(q_k, a_k)$. Each turn-pair is concatenated into a single unit, $h_k = [q_k; a_k]$, and encoded using a bi-encoder retriever $\texttt{B}$ \footnote{A bi-encoder independently encodes each input using shared parameters, enabling efficient embedding-based relevance computation~\cite{lei-etal-2023-unsupervised}.}, yielding a sequence of history embeddings:
\[
\small
\begin{split}
\mathbf{H} = [h_1, h_2, \ldots, h_{n{-}1}]; \;\; h_k=[q_k; a_k] \\
\mathbf{H}^{\text{emb}} = [\texttt{B}(h_1),\texttt{B}(h_2), \ldots, \texttt{B}(h_{n{-}1})] \in \mathbb{R}^{(n-1)\times d}
\end{split}
\]
History embeddings can be stored alongside the raw dialogue text, making retrieval efficient regardless of history length. At query time, the user query $q_n$ is encoded into an embedding $q_n^{\text{emb}}$. This embedding is compared against the turn-pair-level history embeddings $\mathbf{H}^{\text{emb}}$ to obtain a relevance-score sequence $\mathbf{S}$. Using $\mathbf{S}$, \textsc{KadaneDial} (Algorithm~\ref{algo:kadaneX}) identifies one or more consecutive spans in the dialogue history whose cumulative relevance remains high, for example, spans $[h_{s_1{:}e_1}], [h_{s_2{:}e_2}], \dots, [h_{s_x{:}e_x}]$, where each span corresponds to a slice of consecutive conversation. These spans are then concatenated in their original chronological order to preserve dialogue continuity, forming the retrieved context $\mathcal{H}'$. This continuity-preserving sequence $\mathcal{H}'$ is provided to the AI agent as context to answer the current $q_n$ as:
\[
\small
\begin{split}
q_n^{\text{emb}} &= \mathrm{B}(q_n) \in \mathbb{R}^{d\times 1} \\
\mathbf{S} &= \mathbf{H}^{\text{emb}} \cdot {q_n}^{\text{emb}} \in \mathbb{R}^{(n{-}1) \times 1} \\
\mathcal{H}' &= \texttt{KadaneDial}(\mathbf{S}) \\
a_n &= \texttt{LLM}([\mathcal{H}';\, q_n])
\end{split}
\]
In \textsc{KadaneDial}, the classic Kadane's algorithm (\texttt{L7}--\texttt{L14}) is adapted to identify salient context spans in long-form dialogue. The relevance score sequence $\mathbf{S}$ is reinterpreted as a one-dimensional signal, where consecutive high-scoring regions indicate discourse spans that are locally coherent and relevant to the current query. To account for variation in score distributions across heterogeneous dialogues and queries, we standardize the relevance signal using z-score normalization and apply a gain shift controlled by~$\tau$ (\texttt{L1}--\texttt{L4}). Here, $z_i$ is the normalized relevance score at position $i$, and $g_i = z_i - \tau$ measures its excess over a threshold $\tau$: positive values increase a span's cumulative gain, while negative values decrease it. The algorithm then iteratively identifies additional spans, terminating once the best remaining span's cumulative gain falls below a stopping threshold~$\theta$; the top-1 span is always retained so that at least one segment is returned. This design prioritizes recall over precision, favoring the inclusion of borderline-relevant context over the risk of omitting critical evidence. 


\SetKwComment{Comment}{$\triangleright$\ }{}
\SetKwInOut{Input}{Input}
\SetKwInOut{Output}{Output}
\SetKw{Break}{break}
\begin{algorithm}[h]
\small
\caption{$\;$\textsc{KadaneDial}}
\label{algo:kadaneX}
\Input{scores $\mathbf{S} = [s_1, \dots, s_{n-1}]$, \\
gain threshold $\tau$, \\
stopping threshold $\theta$}
\Output{A set of dialogue segments $\mathcal{H}'$}
\vspace{0.1cm}
$\mu \gets \frac{1}{n{-}1} \sum_{i=1}^{n{-}1} s_i$\;
$\sigma \gets \sqrt{\frac{1}{n{-}1} \sum_{i=1}^{n{-}1} (s_i - \mu)^2}$\;
$\mathbf{z} \gets [z_i]_{i=1}^{n{-}1}$ where $z_i = \frac{s_i - \mu}{\sigma}$\;
$\mathbf{g} \gets [g_i]_{i=1}^{n{-}1}$ where $g_i = z_i - \tau$\;
\vspace{0.1cm}
$\mathcal{H}' \gets \emptyset$\;
\While{\textnormal{true}}{
    $m \gets 0$, $\;m^* \gets -\infty$, $\;i_s \gets 1$, $\;i_{\text{temp}} \gets 1$\;
    \For{$j = 1$ \textbf{to} $n{-}1$}{
      \If{$m + g_j > g_j$}{
        $m \gets m + g_j$\;
      }
      \Else{
        $m \gets g_j$, $\;i_{\text{temp}} \gets j$\;
      }
      \If{$m > m^*$}{
        $m^* \gets m$, $\;(i_s, i_e) \gets (i_{\text{temp}}, j)$\;
      }
    }
    \lIf{$\mathcal{H}' \neq \emptyset$ \textbf{and} $m^* < \theta$}{\Break}
    $\mathcal{H}' \gets \mathcal{H}' \cup \{(i_s, i_e)\}$\;
    $g_k \gets -\infty \quad \forall k \in \{i_s, \dots, i_e\}$\;
}
\Return{$\mathcal{H}'$}
\end{algorithm}

\vspace{-0.1cm}
\noindent \textbf{Complexity.} $\:$ Each pass is a single $O(n)$ scan that selects $(s_j, e_j)=\arg\max_{s \le e}\sum_{i=s}^{e} g_i$ over unselected positions and masks the selected positions ($g_i \leftarrow -\infty$), so the selected spans are disjoint and selecting $k$ spans costs $O(kn)$.

\section{Experiment}
\subsection{Benchmarks}
\label{subsec:dataset}
We evaluate on four conversational memory benchmarks: \texttt{LoCoMo}, \texttt{LongMemEval}, \texttt{Long-MT-Bench+}, and \texttt{SCM4LLMs} (Table~\ref{tab:exp_benchmark}). \texttt{LongMemEval} features the longest conversations, averaging 48 sessions, 498 turns, and 103k tokens per conversation, while \texttt{LoCoMo} contains the most test queries with roughly 2k in total. To keep LLM API costs manageable~\footnote{Evaluating all instances would require a prohibitively large number of API calls due to the use of multiple LLM-based baselines and LLM-as-a-judge evaluation in our experiment. For instance, even with the sampling described above, producing the GPT-5.4 block in Table~\ref{tab:result} cost about \$500.}, we use 100 conversations from \texttt{LongMemEval}, which pairs each conversation with a single test query by design, and randomly sample 50 test queries per conversation from \texttt{LoCoMo} (500 total). All other benchmarks are evaluated in full. For retrieval-only methods that require no LLM calls, we report full retrieval accuracy results on all instances of \texttt{LongMemEval} and \texttt{LoCoMo} (i.e., without the sampling described above) in Appendix~\ref{appendix:retrieval_full}.

\begin{table}[h!]
\centering
\small
\resizebox{\linewidth}{!}{%
\begin{tabular}{c|rr|rrr}
\toprule
\textbf{Benchmark} & \multicolumn{1}{c}{\textbf{\# C}} & \multicolumn{1}{c|}{\textbf{\# Q}} & \multicolumn{1}{c}{\textbf{Session}} & \multicolumn{1}{c}{\textbf{Turn}} & \multicolumn{1}{c}{\textbf{Token}} \\ \midrule
\texttt{LoCoMo} & 10 & 1,986 & 27 & 588 & 17k \\
\texttt{LongMemEval} & 500 & 500 & 48 & 498 & 103k \\
\texttt{Long-MT-Bench+} & 11 & 288 & 5 & 130 & 19k \\
\texttt{SCM4LLMs} & 10 & 53 & 1 & 128 & 23k \\ \bottomrule
\end{tabular}%
}
\caption{Statistics of the four benchmarks. \#~C and \#~Q denote the number of conversations and test queries, respectively, as provided in the original datasets. Session, Turn, and Token are averaged per conversation. We use 100 conversations from \texttt{LongMemEval} (\#~C=100/500, \#~Q=100/500) and randomly sample 50 test queries per conversation from \texttt{LoCoMo} (\#~C=10/10, \#~Q=500/1986).}
\vspace{-0.3cm}
\label{tab:exp_benchmark}
\end{table}

\subsection{Baselines and other methods}
\label{subsec:baselines}
We compare \textsc{D-ACR} against seven other methods across three categories: \emph{Non-retrieval}, \emph{\textbf{Retrieval baselines}}, \texttt{Memory construction methods}.
\vspace{-0.2cm}
\begin{itemize}
\setlength\itemsep{-0.2cm}
 \item \emph{No Context} runs without any dialogue history, serving as a lower-bound reference.
 \item \emph{Full Context} prepends the entire dialogue history to the input without retrieval.

 \item \emph{\textbf{BM25}} \cite{10.1561/1500000019} performs sparse lexical retrieval over dialogue history, selecting the top-$k$ units.
 \item \emph{\textbf{Contriever}} \cite{izacard2022contriever} performs dense retrieval over dialogue history using bi-encoder, selecting the top-$k$ units.
 
 \item \texttt{SCM} \cite{10.1007/978-981-95-4158-4_12} compresses dialogue history into concise summaries for dense retrieval, using an agentic framework where the AI assistant controls when retrieval is invoked.
 \item \texttt{SeCom} \cite{pan2025secom} partitions dialogue history into topical segments offline and performs dense retrieval at the segment level after lightweight input compression.
 \item \texttt{MemoChat} \cite{lu2023memochattuningllmsuse} organizes dialogue history into structured memos via segmentation and summarization, then uses LLM to select relevant memos at query time.
\end{itemize}
\vspace{-0.2cm}

\noindent Table~\ref{tab:retrieval_unit} summarizes the retrieval units used by each method. Since D-ACR, \texttt{SCM}, and \texttt{SeCom} include a bi-encoder retriever component, we experiment with multiple retrievers, including variants of Contriever~\cite{izacard2022contriever} and BGE~\cite{chen-etal-2024-m3}, and select \dotuline{facebook/contriever-msmarco} across all methods (Appendix~\ref{appendix:retrieval}). Further experimental details of each method are in Appendix~\ref{appendix:exp_detail}.

\vspace{-0.05cm}

\begin{table}[h!]
\centering
\small
\begin{tabular}{l|l|l}
\toprule
\textbf{Method} & \textbf{Retrieval Unit} & \textbf{Construction} \\
\midrule
\emph{BM25} & Turn-pair, Session & --- \\
\emph{Contriever} & Turn-pair, Session & --- \\
\texttt{SCM} & Per-turn-pair summary & Offline \\
\texttt{SeCom} & Segment & Offline \\
\texttt{MemoChat} & Per-segment summary & Offline \\
\textsc{D-ACR} & Segment & On-demand \\
\bottomrule
\end{tabular}%
\caption{Retrieval unit used by each method, and how each unit is constructed. Turn-pair and session are native units of the dialogue and require no construction (---). For \texttt{SCM}, \texttt{SeCom}, and \texttt{MemoChat}, units are constructed offline prior to the query; D-ACR constructs segments on-demand at query time (Appendix \ref{para_cost}).}
\label{tab:retrieval_unit}
\vspace{-0.3cm}
\end{table}

\noindent Note that all compared methods including ours are training-free, relying on off-the-shelf retrievers and LLMs. They differ instead in their strategy for constructing and retrieving memory units, via native dialogue units (turn, session), summarization, segmentation, or hybrid approaches.

\subsection{Conversational AI Assistants}
\label{subsec:ai_assistants}
We evaluate methods across AI assistants (LLMs) spanning both proprietary and open-source models. D-ACR and retrieval baselines operate independently of the underlying LLMs, as they require no offline memory construction. In contrast, other methods (\texttt{SCM}, \texttt{SeCom}, \texttt{MemoChat}) rely on LLMs during memory construction, making their performance sensitive to the choice of model. Table~\ref{tab:api_price} summarizes the per-million-token input and output costs for all proprietary APIs used as AI assistants.

\begin{table}[htp!]
\centering
\small
\resizebox{\linewidth}{!}{%
\begin{tabular}{l|l|r|r|r|r}
\toprule
\textbf{Model} & \textbf{Provider} & \textbf{Released} & \makecell{\textbf{Context} \\ \textbf{Limit}} & \makecell{\textbf{Input} \\ \textbf{Price}} & \makecell{\textbf{Output} \\ \textbf{Price}} \\
\midrule
GPT 5.4 & OpenAI & 2026-03 & 1M & \$ 2.50 & \$ 15.00 \\ 
Claude Sonnet 4.6 & Anthropic & 2026-02 & 1M & \$ 3.00 & \$ 15.00 \\ \bottomrule
\end{tabular}%
}
\caption{Release date, context limit, and per-million-token pricing for the proprietary APIs used as AI assistants at the time of writing.}
\label{tab:api_price}
\vspace{-0.1cm}
\end{table}

\noindent For open-source models, we include two long-context models capable of ingesting the full dialogue histories in our benchmarks, enabling a fair comparison against \emph{Full Context} baselines: \dotuline{Qwen3-30B-A3B-Instruct-2507}~\cite{yang2025qwen3technicalreport} and \dotuline{Llama-3.3-70B}~\cite{meta2024llama3}, supporting input context windows of 262K and 128K tokens, respectively. Appendix~\ref{growth_llm_context} discusses the trend in input context limits and its implications.



\begin{table*}[t]
\centering
\small
\resizebox{\textwidth}{!}{%
\begin{tabular}{ll|cccc|cccc|cccc||cccc}
\toprule
& \textbf{Method} & \textbf{H@1} & \textbf{H@3} & \textbf{H@5} & \textbf{H} & \textbf{R@1} & \textbf{R@3} & \textbf{R@5} & \textbf{R} & \textbf{P@1} & \textbf{P@3} & \textbf{P@5} & \textbf{P} & \textbf{N@1} & \textbf{N@3} & \textbf{N@5} & \textbf{N} \\
\midrule
\multirow{8}{*}{\rotatebox{90}{\texttt{LoCoMo}}}
& \emph{BM25} \scriptsize{\textsc{(T)}}       & 0.27 & 0.44 & 0.51 & 0.57 & 0.25 & 0.40 & 0.46 & 0.51 & 0.27 & 0.15 & 0.11 & 0.06 &   2 &   6 &  10 &  20 \\
& \emph{BM25} \scriptsize{\textsc{(S)}}       & 0.51 & 0.71 & \uline{0.80} & \uline{0.89} & 0.46 & \uline{0.64} & \uline{0.72} & \uline{0.81} & 0.51 & 0.25 & 0.18 & \uline{0.11} &  23 &  70 & 116 & 233 \\
& \emph{Contriever} \scriptsize{\textsc{(T)}} & 0.38 & 0.62 & 0.71 & 0.79 & 0.33 & 0.56 & 0.64 & 0.72 & 0.38 & 0.23 & 0.16 & 0.09 &   2 &   6 &  10 &  20 \\
& \emph{Contriever} \scriptsize{\textsc{(S)}} & 0.42 & 0.63 & 0.71 & 0.84 & 0.37 & 0.56 & 0.64 & 0.78 & 0.42 & 0.23 & 0.16 & 0.10 &  22 &  65 & 109 & 217 \\
& \texttt{SCM} & 0.36 & 0.59 & 0.68 & 0.77 & 0.31 & 0.50 & 0.59 & 0.68 & 0.36 & 0.21 & 0.15 & 0.09 & 2 & 6 & 10 & 20 \\
& \texttt{SeCom}        & 0.43 & 0.65 & 0.73 & 0.84 & 0.37 & 0.57 & 0.66 & 0.78 & 0.43 & 0.23 & 0.17 & 0.10 & 17 & 51 & 85 & 173 \\
& \texttt{MemoChat}     & \textbf{0.65} & \uline{0.75} & 0.76 & 0.76 & \textbf{0.57} & 0.67 & 0.69 & 0.69 & \textbf{0.65} & \textbf{0.64} & \textbf{0.64} & \textbf{0.64} & 23 & 32 & 35 & 37 \\
& D-ACR        & \uline{0.52} & \textbf{0.81} & \textbf{0.90} & \textbf{0.96} & \uline{0.47} & \textbf{0.74} & \textbf{0.82} & \textbf{0.92} & \uline{0.52} & \uline{0.30} & \uline{0.20} & 0.10 &  24 & 51 & 70 & 112 \\
\midrule

\multirow{8}{*}{\rotatebox{90}{\texttt{LongMemEval}}}
& \emph{BM25} \scriptsize{\textsc{(T)}}       & 0.51 & 0.68 & 0.77 & 0.83 & 0.44 & 0.58 & 0.66 & 0.73 & 0.51 & 0.24 & 0.17 & 0.10 &   2 &   6 &  10 &  20 \\
& \emph{BM25} \scriptsize{\textsc{(S)}}       & \uline{0.70} & 0.84 & 0.91 & 0.96 & \uline{0.59} & 0.76 & 0.83 & 0.89 & \uline{0.70} & 0.36 & 0.25 & 0.14 &  12 &  35 &  58 & 115 \\
& \emph{Contriever} \scriptsize{\textsc{(T)}} & 0.63 & 0.85 & \uline{0.94} & \uline{0.98} & 0.53 & 0.73 & 0.83 & 0.92 & 0.63 & 0.32 & 0.24 & 0.15 &   2 &   6 &  10 &  20 \\
& \emph{Contriever} \scriptsize{\textsc{(S)}} & 0.68 & \uline{0.89} & 0.91 & 0.97 & 0.50 & \uline{0.84} & \uline{0.90} & \uline{0.96} & 0.68 & 0.45 & \uline{0.31} & 0.16 &  12 &  34 &  56 & 111 \\
& \texttt{SCM} & 0.61 & 0.81 & 0.90 & 0.97 & 0.49 & 0.68 & 0.81 & 0.91 & 0.61 & 0.32 & 0.24 & 0.15 & 2 & 6 & 10 & 20 \\
& \texttt{SeCom}        & 0.60 & 0.80 & 0.84 & 0.91 & 0.45 & 0.75 & 0.83 & 0.90 & 0.60 & 0.40 & 0.28 & 0.15 & 11 & 32 & 52 & 103 \\

& \texttt{MemoChat}    & 0.69 & 0.71 & 0.71 & 0.71 & 0.55 & 0.63 & 0.64 & 0.64 & 0.69 & \textbf{0.68} & \textbf{0.68} & \textbf{0.68} & 9 & 12 & 13 & 13 \\
& D-ACR        & \textbf{0.85} & \textbf{0.98} & \textbf{0.99} & \textbf{0.99} & \textbf{0.68} & \textbf{0.93} & \textbf{0.98} & \textbf{0.99} & \textbf{0.85} & \uline{0.47} & \uline{0.31} & \uline{0.26} &  22 &  51 &  69 &  81 \\
\bottomrule
\end{tabular}%
}
\caption{Evaluation of retrieval accuracy on \texttt{LoCoMo} and \texttt{LongMemEval}. We report Hit@k (H@k), Recall@k (R@k), and Precision@k (P@k) for $\text{k} = 1, 3, 5$, along with metrics computed over the full set of retrieved results by each method (denoted as H, R, P). For D-ACR and \texttt{MemoChat}, which dynamically determine how many results to retrieve, this is the number of results the method itself returns, whereas for \emph{BM25}, \emph{Contriever}, \texttt{SCM}, and \texttt{SeCom}, the top-$k$ is fixed to 10. N@k denotes the average number of dialogue turns covered by the results each method retrieves, included to account for 
differences in retrieval unit granularity (turn-pair, session, or segment) across methods. For comparable accuracy, a lower N@k ($\downarrow$) is preferable. \textsc{(T)} and \textsc{(S)} denote turn-pair-level and session-level retrieval units, respectively. All methods requiring LLM-based memory construction (summarization, segmentation and selection) use GPT 5.4. The best score per benchmark is \textbf{bolded} and the second-best is \underline{underlined}.
}
\label{tab:retrieval_result}
\vspace{-0.3cm}
\end{table*}

\subsection{Evaluation Metrics}
\label{subsec:exp_eval}
We evaluate methods along two axes: Retrieval Accuracy and Answer Quality. Retrieval Accuracy measures whether the relevant evidence context is retrieved, while Answer Quality measures whether the retrieved context leads to a correct response.

\vspace{-0.2cm}
\paragraph{Retrieval Accuracy} $\;$ \texttt{LoCoMo} and \texttt{LongMemEval}
provide ground-truth annotations of which turns are evidences to each test question, enabling direct retrieval evaluation. We report Hit, Recall, and Precision, averaged over test queries:
\vspace{-0.2cm}
\begin{itemize}
\setlength\itemsep{-0.1cm}
  \item \textbf{Hit@k} indicates whether any gold context appears in the top-$k$ results.
  \item \textbf{Recall@k} is the proportion of gold contexts covered by the top-$k$ results.
  \item \textbf{Precision@k} is the proportion of top-$k$ results that include gold context.
  \vspace{-0.1cm}
\end{itemize}

\paragraph{Answer Quality} $\;$ We adopt an LLM-as-a-judge approach~\cite{3666122.3668142}, where a judge model assigns a score from 0 to 1 based on how well the model response answers the user question. Here, the model response is generated by an AI assistant conditioned on the retrieved dialogue context. We use GPT-5.5 as the judge model. The judge is provided with the user question, the model response, and the benchmark gold response as a reference (Appendix~\ref{appendix:llm-as-a-judge}). The gold response is used as a reference, allowing semantically equivalent responses with different wording to receive high scores. Because the response is generated from the retrieved dialogue context, this metric also serves as an indirect proxy for retrieval effectiveness on benchmarks without retrieval annotations.\footnote{To check judge reliability, we re-score \texttt{Long-MT-Bench+} and \texttt{SCM4LLMs}, which lack retrieval labels, with Claude Sonnet 5 as a second judge. Its scores correlate strongly with those of GPT-5.5 (Pearson $r{=}0.911$, $p{<}0.001$; Appendix~\ref{app:second-judge}).} For \texttt{LoCoMo} and \texttt{LongMemEval}, which contain short factual gold responses, we additionally report Exact Match (EM), which is 1 if the lowercased gold answer is a substring of the lowercased model response and 0 otherwise. EM is omitted for other benchmarks due to their verbose gold responses.


\subsection{Result}
\label{subsec:exp_result}

\subsubsection{Retrieval Accuracy}
\label{subsubsec:result_retrieval_acc}

\begin{figure}[h!]
    \centering
    \includegraphics[width=1.0\linewidth]{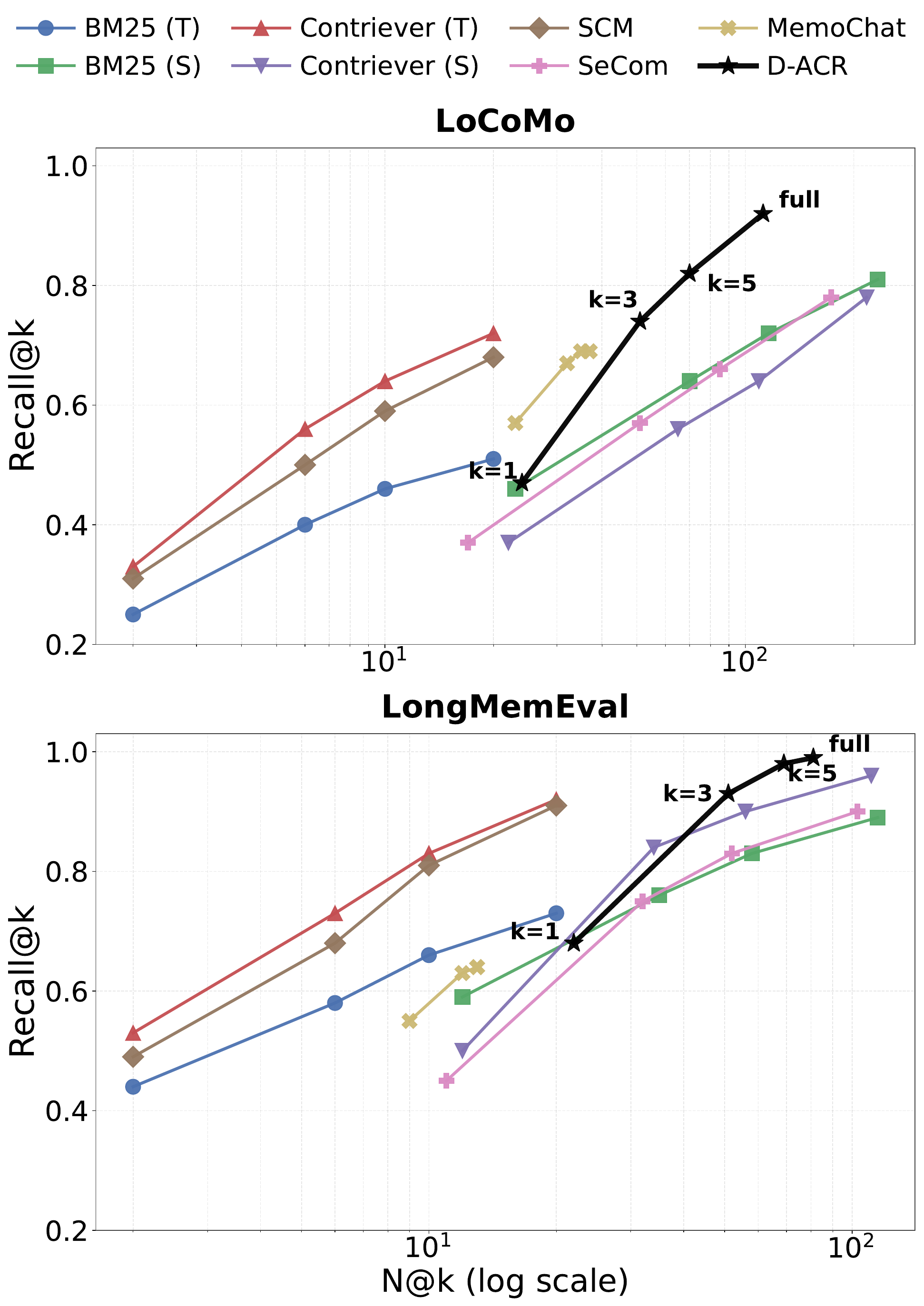}
    \vspace{-0.3cm}
    \caption{Recall@k vs.\ N@k on \texttt{LoCoMo} and \texttt{LongMemEval}. Each line traces one method across $k{=}1,3,5,\text{full (or 10)}$. A curve closer to the top-left is more efficient, recovering more gold evidence per top-k. D-ACR reaches the highest recall on both benchmarks with fewer turns than session/segment-level methods.}
\label{fig:retrieval_efficiency}
\vspace{-0.4cm}
\end{figure}

Table~\ref{tab:retrieval_result} compares retrieval accuracy of all the methods on \texttt{LoCoMo} and \texttt{LongMemEval}. D-ACR consistently achieves strong performance. Importantly, when allowed to determine its own retrieval scope, D-ACR recovers nearly all of the relevant context, achieving the highest H (Hit) among all methods (H=96\% on \texttt{LoCoMo} and H=99\% on \texttt{LongMemEval}). At the same time, it retrieves fewer turns than other high-performing methods. On \texttt{LoCoMo}, D-ACR retrieves 112 turns on average, compared to 173 turns for \texttt{SeCom} and 233 and 217 turns for session-level retrieval (S) using BM25 and Contriever, respectively. These results suggest that D-ACR captures the necessary dialogue context both accurately and efficiently, as Figure~\ref{fig:retrieval_efficiency} shows more clearly.

Among the retrieval baselines, session-level retrieval (S) outperforms its turn-pair-level counterpart (T) in most Hit and Recall metrics, since sessions inherently cover more surrounding context. However, a session is a noisy unit that retrieves far more turns than necessary, motivating the need for a memory construction method that draws tighter boundaries around relevant context. Retrieval performance, however, is highly sensitive to how that memory is constructed and each choice introduces its own trade-off. \texttt{SCM} compresses at the finest level, summarizing each turn-pair; this trails \emph{Contriever} (T) across all metrics, showing that fine-grained summarization loses detail the retriever needs. \texttt{SeCom} applies only shallow compression on top of offline segments, but because those boundaries are fixed independent of any query, they can just as easily split relevant context apart as capture it. D-ACR draws boundaries at query time instead, avoiding this mismatch entirely. \texttt{MemoChat} compresses furthest, replacing each segment with a summary. When these summaries lose specific details, retrieval can no longer ground the query in any segment, falling back to \textit{NOTO} (none of the above) in over 20\% of \texttt{LongMemEval} queries. This fragility is also backbone-dependent (Table \ref{tab:result}), e.g., substituting other models for GPT-5.4 degrades results on both benchmarks, suggesting that the summarization style of the underlying model governs how much detail survives for retrieval.

In addition, Table~\ref{tab:result_segment} shows the granularity of segmentation-based methods. \texttt{MemoChat} produces segments averaging 22.2 turns on \texttt{LoCoMo} and 10.3 turns on \texttt{LongMemEval}, while \texttt{SeCom} similarly decreases from 16.6 to 10.3 turns. This suggests that segment boundaries are largely determined by the structural properties of the dialogue itself, before the query is known. In contrast, D-ACR identifies segments at retrieval time, allowing boundaries to adapt to the current query. 

\begin{table}[htp!]
\centering
\small
\begin{tabular}{c|r|r|r|r}
\toprule
 & \multicolumn{2}{c|}{\texttt{LoCoMo}} & \multicolumn{2}{c}{\texttt{LongMemEval}} \\[1.5pt]
 & \multicolumn{1}{c}{TpS.} & \multicolumn{1}{c|}{RS.} & \multicolumn{1}{c}{TpS.} & \multicolumn{1}{c}{RS.} \\
\midrule
\texttt{MemoChat} & 22.2 & 1.6 & 10.3 & 1.3 \\
\texttt{SeCom}    & 16.6 & 10.0 & 10.3 & 10.0 \\
\textsc{D-ACR}    &  8.9 & 12.6 & 12.0 & 6.8 \\
\bottomrule
\end{tabular}
\caption{Comparison of segment-level approaches in terms of average Turns per Segment (TpS.) and Retrieved Segments (RS.) on \texttt{LoCoMo} and \texttt{LongMemEval}. TpS.\ reflects segmentation granularity; RS.\ indicates the number of segments retrieved per query (automatic for \texttt{MemoChat} and \textsc{D-ACR}; fixed for \texttt{SeCom} as 10).}
\vspace{-0.1cm}
\label{tab:result_segment}
\end{table}

\begin{figure}[h!]
    \vspace{-0.1cm}
    \centering
    \includegraphics[width=1.0\linewidth]{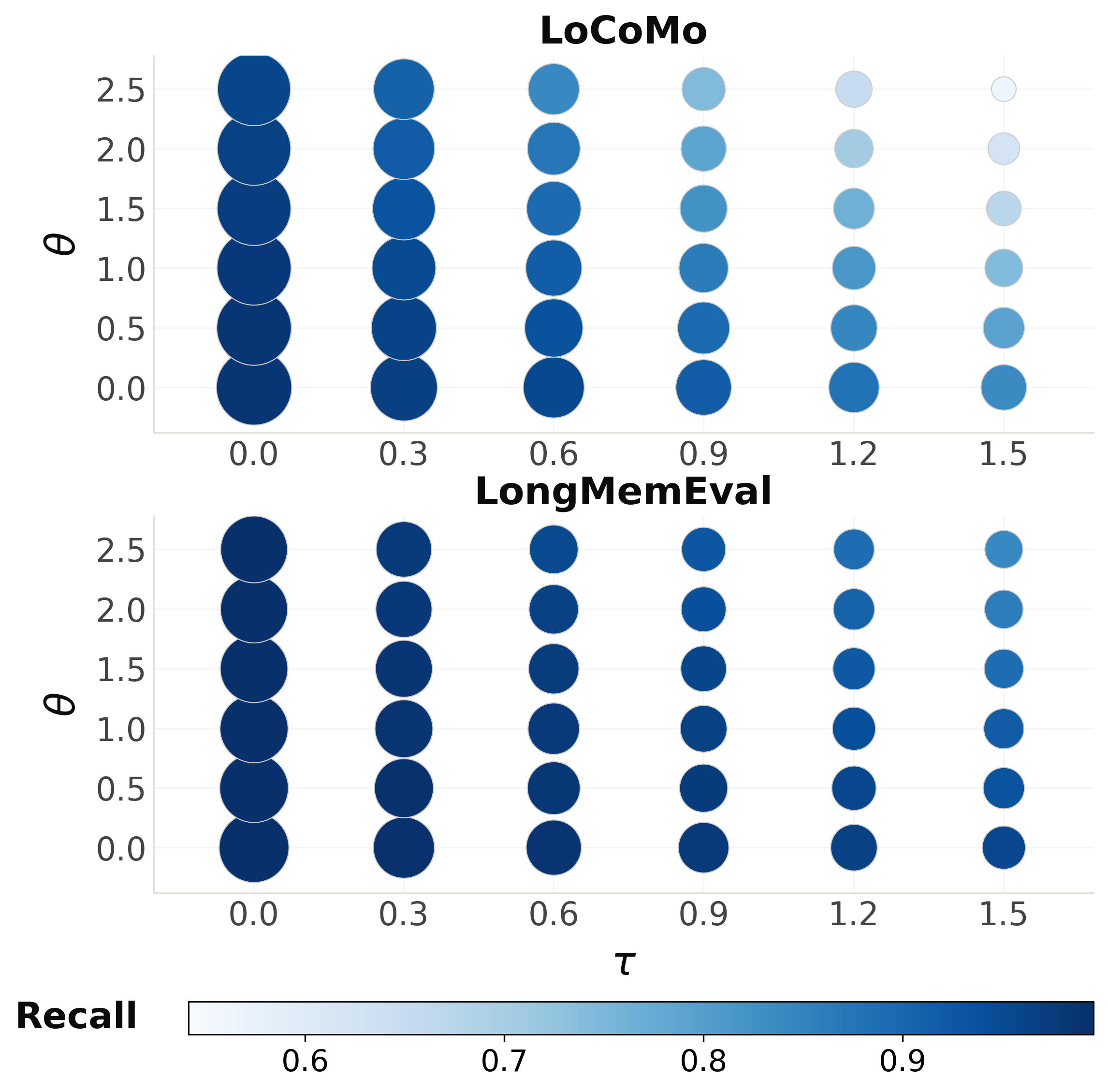}
    \vspace{-0.3cm}
    \caption{Ablation of hyperparameters $\tau$ and $\theta$. Bubble color encodes Recall (darker = higher recall) and bubble size encodes N (larger = more turns retrieved). Darker and smaller bubbles indicate more efficient retrieval. We use $\tau$=0.6 and $\theta$=1.0 for all benchmarks.}
    \vspace{-0.3cm}
\label{fig:hyperparameter_ablation}
\end{figure}

\noindent In addition, the table provides insight into how \texttt{MemoChat} favors precision in retrieval. \texttt{MemoChat} retrieves only about one or two memories per query (RS.) during its memo selection stage. In contrast, D-ACR retrieves as many spans as warranted by the relevance signal. Due to the design of \textsc{KadaneDial}, segments with sustained relevance are naturally preferred over isolated relevance peaks, resulting in relatively large top-1 span: N@1 of 22--24 turns despite an average retrieved segment size of only 9--12 turns (TpS.). On top of the top-1 span, smaller additional spans are identified whenever they have cumulative gains, allowing potentially relevant context to be retained. Together, these design choices preserve supporting evidence, contributing to D-ACR's strong retrieval performance on dialogue (Appendix~\ref{subsec:recall_precision}). This flexibility does not come at the cost of careful tuning. Because relevance scores are z-score normalized, $\tau$ and $\theta$ operate on a standardized scale that transfers across dialogues (Algorithm~\ref{algo:kadaneX}), and recall stays high across a broad region (Figure~\ref{fig:hyperparameter_ablation}).

\paragraph{Retrieval Efficiency}
\label{subsec:retrieval_efficiency}
Figure~\ref{fig:retrieval_efficiency} plots Recall@k against the average retrieved context size N@k for $k{=}1,3,5,\text{full (or 10)}$. A curve closer to the top-left recovers more evidence per top-k. On \texttt{LoCoMo}, D-ACR reaches Recall@3 of 0.74 with 51 turns, the same context in which \texttt{SeCom} reaches 0.57, and Recall@5 of 0.82 with 70 turns, whereas session-level methods and \texttt{SeCom} reach at most 0.72 with 85--116 turns. On \texttt{LongMemEval}, it reaches Recall@5 of 0.98 with 69 turns versus at most 0.90 with 52--58. This suggests that D-ACR retrieves relevant spans more efficiently than other high-performing session- and segment-level methods by drawing tighter boundaries around the evidence, reaching higher recall with fewer turns overall.

\paragraph{Comparison with static expansion.}
Since \textsc{KadaneDial} has no explicit budget, its gains could stem from retrieving more context rather than from adaptive boundaries. We therefore compare against two fixed-width alternatives built on the same \texttt{Contriever} scores as D-ACR. \textit{Top-$k$+Neighbor} widens each of the top-10 turn-pairs by $K$ turn-pairs on both sides, merging overlaps in chronological order. \textit{Sliding Window} runs \textsc{KadaneDial} on the same normalized scores with every span fixed to $W$ turn-pairs, isolating adaptive from fixed width. Table~\ref{tab:expansion} shows that on \texttt{LoCoMo}, D-ACR attains higher Hit and Recall than Top-$k$+Neighbor at every $K$, even at $K{=}4$, which retrieves more turns (125 vs.\ 112). On \texttt{LongMemEval}, $K{\geq}2$ nearly matches D-ACR (e.g., 0.99 Hit and 0.97 Recall at $K{=}2$) with fewer turns (57 vs.\ 81), so the benefit of adaptive boundaries is modest there, consistent with the high Hit of \texttt{Contriever} (T) alone (0.98). Sliding Window is sensitive to width (\texttt{LoCoMo} Hit falls from 0.78 to 0.55 as $W$ grows from 10 to 20), suggesting that span width is better adapted to each query than fixed in advance.

\begin{table}[t]
\centering\small
\setlength{\tabcolsep}{3pt}
\resizebox{\columnwidth}{!}{%
\begin{tabular}{ll|rcc|rcc}
\toprule
& & \multicolumn{3}{c|}{\texttt{LoCoMo}} & \multicolumn{3}{c}{\texttt{LongMemEval}} \\[2pt]
Method & Setting & N & H & R & N & H & R \\
\midrule
D-ACR & -- & 112 & 0.96 & 0.92 & 81 & 0.99 & 0.99 \\
\midrule
\multirow{4}{*}{Top-$k$+Nbr.}
 & $K{=}1$ & 50  & 0.90 & 0.84 & 41 & 0.98 & 0.95 \\
 & $K{=}2$ & 76  & 0.91 & 0.86 & 57 & 0.99 & 0.97 \\
 & $K{=}3$ & 102 & 0.92 & 0.87 & 73 & 0.99 & 0.98 \\
 & $K{=}4$ & 125 & 0.93 & 0.88 & 88 & 0.99 & 0.98 \\
\midrule
\multirow{3}{*}{Sliding}
 & $W{=}10$ & 87 & 0.78 & 0.72 & 75 & 0.98 & 0.94 \\
 & $W{=}15$ & 77 & 0.70 & 0.64 & 79 & 0.96 & 0.91 \\
 & $W{=}20$ & 64 & 0.55 & 0.49 & 77 & 0.90 & 0.81 \\
\bottomrule
\end{tabular}}
\caption{Retrieval comparison with fixed-width context expansion. N: retrieved turns, H: Hit, R: Recall. Top-$k$+Nbr.\ (Neighbor) widens the top-10 results by $K$ turn-pairs on each side and merges overlaps. Sliding runs \textsc{KadaneDial} with span width fixed to $W$ turn-pairs.}
\vspace{-0.3cm}
\label{tab:expansion}
\end{table}

\newcolumntype{G}{>{\columncolor{gray!10}}c}
\begin{table*}[t!]
\centering
\small
\resizebox{\textwidth}{!}{%
\begin{tabular}{cl|G|cc|cc|G|cc|cc|G|c|G|c}
\toprule
& & \multicolumn{5}{c|}{\texttt{LoCoMo}} & \multicolumn{5}{c|}{\texttt{LongMemEval}} & \multicolumn{2}{c|}{\makecell{\texttt{Long} \\ \texttt{MT-Bench+}}} & \multicolumn{2}{c}{\footnotesize\texttt{SCM4LLMs}} \\ \midrule
& \textbf{Method} & \textbf{N} & \textbf{H} & \textbf{R} & \textbf{EM} & \textbf{Judge} & \textbf{N} & \textbf{H} & \textbf{R} & \textbf{EM} & \textbf{Judge} & \textbf{N} & \textbf{Judge} & \textbf{N} & \textbf{Judge} \\ \midrule

\multirow{11}{*}{\rotatebox{90}{GPT 5.4}}
& \emph{No Context}     & 0 & 0.00 & 0.00 & 0.043 & 0.163 & 0  & 0.00 & 0.00 & 0.000 & 0.065 & 0 & 0.411 & 0 & 0.438 \\
& \emph{Full Context}   & 588 & 1.00 & 1.00 & 0.301 & 0.827 & 494 & 1.00 & 1.00 & 0.620 & 0.805 & 130 & 0.877 & 128 & 0.704 \\ \cmidrule{2-16}
& \emph{BM25} \scriptsize{\textsc{(T)}}       & 20 & 0.57 & 0.51 & 0.231 & 0.563 & 20  & 0.83 & 0.73 & 0.540 & 0.670 & 20 & 0.830 & 20 & 0.706 \\
& \emph{BM25} \scriptsize{\textsc{(S)}}       & 233 & \uline{0.89} & \uline{0.81} & \uline{0.312} & \uline{0.764} & 115  & 0.96 & 0.89 & 0.570 & 0.735 & — & — & — & — \\
& \emph{Contriever} \scriptsize{\textsc{(T)}} & 20 & 0.79 & 0.72 & 0.284 & 0.716 & 20  & \uline{0.98} & 0.92 & \uline{0.670} & 0.815 & 20 & \uline{0.890} & 20 & \uline{0.800} \\
& \emph{Contriever} \scriptsize{\textsc{(S)}} & 217 & 0.84 & 0.78 & 0.280 & 0.721 & 111  & 0.97 & \uline{0.96} & 0.640 & 0.820 & — & — & — & — \\
& \texttt{SCM}          & 20  & 0.77 & 0.68 & 0.181 & 0.552 &  20 & 0.97 & 0.91 & 0.480 & 0.620 & 20 & 0.795 & 20 & 0.779 \\
& \texttt{SeCom}        & 173 & 0.84 & 0.78 & 0.281 & 0.742 & 103 & 0.91 & 0.90 & 0.620 & \uline{0.840} & 62 & \textbf{0.900} & 114 & 0.730 \\
& \texttt{MemoChat} & 37  & 0.76 & 0.69 & 0.263 & 0.671 & 13  & 0.71 & 0.64 & 0.430 & 0.570 & 7 & 0.876 & 15 & 0.776 \\
& \texttt{MemoChat}$^\dag$ & 37  & 0.76 & 0.69 & 0.133 & 0.416 & 13  & 0.71 & 0.64 & 0.090 & 0.160 & 7 & 0.582 & 15 & 0.617 \\ 
& \textsc{D-ACR} & 112 & \textbf{0.96} & \textbf{0.92} & \textbf{0.313} & \textbf{0.817} & 81  & \textbf{0.99} & \textbf{0.99} & \textbf{0.690} & \textbf{0.850} & 16 & 0.885 & 22 & \textbf{0.833} \\ \midrule[0.6pt]

\multirow{11}{*}{\rotatebox{90}{Claude Sonnet 4.6}}
& \emph{No Context}     & 0  & 0.00 & 0.00 & 0.005 & 0.001 & 0 & 0.00 & 0.00 & 0.000 & 0.020 & 0 & 0.211 & 0 & 0.442 \\
& \emph{Full Context}   & 588 & 1.00 & 1.00 & 0.342 & 0.809 & 494 & 1.00 & 1.00 & 0.610 & 0.810 & 130 & 0.869 & 128 & 0.736 \\ \cmidrule{2-16}
& \emph{BM25} \scriptsize{\textsc{(T)}}       & 20  & 0.57 & 0.51 & 0.211 & 0.535 & 20 & 0.83 & 0.73 & 0.540 & 0.655 & 20 & 0.774 & 20 & \textbf{0.821} \\
& \emph{BM25} \scriptsize{\textsc{(S)}}       & 233 & \uline{0.89} & \uline{0.81} & 0.311 & 0.733 & 115 & 0.96 & 0.89 & 0.600 & 0.805 & — & — & — & — \\
& \emph{Contriever} \scriptsize{\textsc{(T)}} & 20 & 0.79 & 0.72 & 0.299 & 0.703 & 20 & \uline{0.98} & 0.92 & \textbf{0.700} & \uline{0.825} & 20 & 0.847 & 20 & 0.787 \\
& \emph{Contriever} \scriptsize{\textsc{(S)}} & 217 & 0.84 & 0.78 & 0.273 & 0.714 & 111 & 0.97 & \uline{0.96} & 0.640 & \uline{0.825} & — & — & — & — \\
& \texttt{SCM}          & 20 & 0.75 & 0.67 & 0.191 & 0.515 & 20 & 0.97 & 0.92 & 0.610 & 0.740 & 20 & 0.721 & 20 & 0.745 \\
& \texttt{SeCom}        &  92 & 0.86  & \uline{0.81} & \uline{0.316} & \uline{0.745} & 105 & 0.96 & 0.95 & 0.610 & 0.820 & 62 & \textbf{0.865} & 84 & \uline{0.802} \\
& \texttt{MemoChat}     &  26 & 0.60  & 0.53 & 0.212 & 0.545 & 15 & 0.65 & 0.52 & 0.410 & 0.530 & 8 & 0.632 & 10 & 0.670 \\
& \texttt{MemoChat}$^\dag$     & 26  & 0.60 & 0.53 & 0.110 & 0.281 & 15 & 0.65 & 0.52 & 0.140 & 0.200 & 8 & 0.366 & 10 & 0.540 \\ 
& \textsc{D-ACR} & 112 & \textbf{0.96} & \textbf{0.92} & \textbf{0.343} & \textbf{0.816} & 81 & \textbf{0.99} & \textbf{0.99} & \uline{0.680} & \textbf{0.830} & 16 & \uline{0.849} & 22 & \uline{0.802} \\ \midrule[0.6pt]

\multirow{11}{*}{\rotatebox{90}{Qwen3 30B}}
& \emph{No Context}     & 0  & 0.00 & 0.00 & 0.026 & 0.207 & 0 & 0.00 & 0.00 & 0.020 & 0.060 & 0 & 0.444 & 0 & 0.472 \\
& \emph{Full Context}   & 588 & 1.00 & 1.00 & 0.306 & 0.700 & 494 & 1.00 & 1.00 & 0.480 & 0.610 & 130 & 0.839 & 128 & 0.698 \\ \cmidrule{2-16}
& \emph{BM25} \scriptsize{\textsc{(T)}}       & 20  & 0.57 & 0.51 & 0.217 & 0.494 & 20 & 0.83 & 0.73 & 0.540 & 0.660 & 20 & 0.762 & 20 & 0.708 \\
& \emph{BM25} \scriptsize{\textsc{(S)}}       & 233 & \uline{0.89} & \uline{0.81} & 0.283 & 0.656 & 115 & 0.96 & 0.89 & 0.600 & 0.705 & — & — & — & — \\
& \emph{Contriever} \scriptsize{\textsc{(T)}} & 20 & 0.79 & 0.72 & 0.276 & 0.616 & 20 & \uline{0.98} & 0.92 & \textbf{0.660} & \textbf{0.780} & 20 & 0.823 & 20 & 0.717 \\
& \emph{Contriever} \scriptsize{\textsc{(S)}} & 217 & 0.84 & 0.78 & 0.250 & 0.649 & 111 & 0.97 & \uline{0.96} & 0.640 & \uline{0.725} & — & — & — & — \\
& \texttt{SCM}          & 20 & 0.61 & 0.52 & 0.135 & 0.425 & 20 & 0.95 & 0.90 & 0.390 & 0.565 & 20 & 0.715 & 20 & \uline{0.745} \\
& \texttt{SeCom}        & 194 & 0.81 & 0.74 & 0.240 & 0.638 & 41 & 0.45 & 0.38 & 0.250 & 0.350 & 47 & \textbf{0.835} & 51 & 0.717 \\
& \texttt{MemoChat}     & 87 & 0.46 & 0.39 & 0.141 & 0.396 & 13 & 0.34 & 0.29 & 0.273 & 0.344 & 8 & 0.721 & 15 & 0.727 \\
& \texttt{MemoChat}$^\dag$     & 87 & 0.46 & 0.39 & 0.061 & 0.235 & 13 & 0.34 & 0.29 & 0.039 & 0.084 & 8 & 0.542 & 15 & 0.671 \\ 
& \textsc{D-ACR} & 112 & \textbf{0.96} & \textbf{0.92} & \textbf{0.312} & \textbf{0.716} & 81 & \textbf{0.99} & \textbf{0.99} & \uline{0.650} & 0.710 & 16 &  \uline{0.832} & 22 & \textbf{0.774} \\ \midrule[0.6pt]

\multirow{11}{*}{\rotatebox{90}{Llama 3.3 70B}}
& \emph{No Context}     & 0  & 0.00 & 0.00 & 0.031 & 0.172 & 0 & 0.00 & 0.00 & 0.030 & 0.055 & 0 & 0.382 & 0 & 0.491 \\
& \emph{Full Context}   & 588 & 1.00 & 1.00 & 0.286 & 0.704 & 494 & 1.00 & 1.00 & 0.400 & 0.530 & 130 & 0.738 & 128 & 0.755 \\ \cmidrule{2-16}
& \emph{BM25} \scriptsize{\textsc{(T)}}       & 20  & 0.57 & 0.51 & 0.240 & 0.533 & 20 & 0.83 & 0.73 & 0.605 & 0.690 & 20 & 0.714 & 20 & 0.745 \\
& \emph{BM25} \scriptsize{\textsc{(S)}}       & 233 & \uline{0.89} & \uline{0.81} & 0.296 &  0.679 & 115 & 0.96 & 0.89 & 0.580 & 0.720 & — & — & — & — \\
& \emph{Contriever} \scriptsize{\textsc{(T)}} & 20 & 0.79 & 0.72 & \uline{0.297} & \uline{0.692} & 20 & \uline{0.98} & 0.92 & \textbf{0.670} & \uline{0.780} & 20 & \textbf{0.806} & 20 & \uline{0.774} \\
& \emph{Contriever} \scriptsize{\textsc{(S)}} & 217 & 0.84 & 0.78 & 0.260 & 0.661 & 111 & 0.97 & \uline{0.96} & 0.580 & 0.695 & — & — & — & — \\
& \texttt{SCM}          & 20 & 0.69 & 0.60 & 0.191 & 0.503 & 20 & 0.96 & 0.90 & 0.570 & 0.670 & 20 & 0.703 & 20 & 0.698 \\
& \texttt{SeCom}        & 167 & 0.83 & 0.75 & 0.268 & 0.677 & 84 & 0.66 & 0.57 & 0.370 & 0.510 & 64 & 0.750 & 97 & 0.736 \\
& \texttt{MemoChat}     & 94 & 0.26 & 0.21 & 0.090 & 0.234 & 134 & 0.19 & 0.15 & 0.078 & 0.117 & 13 & 0.523 & 21 & 0.642 \\
& \texttt{MemoChat}$^\dag$     & 94 & 0.26 & 0.21 & 0.015 & 0.050 & 134 & 	0.19 & 0.15  & 0.013 & 0.078 & 13 & 0.274 & 21 & 0.491 \\ 
& \textsc{D-ACR} & 112 & \textbf{0.96} & \textbf{0.92} & \textbf{0.315} & \textbf{0.752} & 81 & \textbf{0.99} & \textbf{0.99} & \textbf{0.670} & \textbf{0.805} & 16 & \textbf{0.806} & 22 & \textbf{0.783} \\

\bottomrule
\end{tabular}%
}
\caption{
Evaluation across four LLMs and four benchmarks. For each method, we report the retrieved context size \textbf{N} (\colorbox{gray!10}{shaded}), hit \textbf{H}, and recall \textbf{R} as upstream retrieval statistics, and exact match \textbf{EM} and LLM-judge score (\textbf{Judge}) as the downstream answer-quality metrics; \texttt{Long-MT-Bench+} and \texttt{SCM4LLMs} report only \textbf{N} and \textbf{Judge}, as ground-truth retrieval turns are not annotated.
\emph{No Context} and \emph{Full Context} give the lower- and upper-bound references for each benchmark.
\textsc{(T)} and \textsc{(S)} denote turn- and session-level retrieval granularity for \emph{BM25} and \emph{Contriever}; session-level results (\textsc{S}) are omitted for \texttt{Long-MT-Bench+} and \texttt{SCM4LLMs} since each dialogue contains only 5 and 1 session(s), respectively, making session-level retrieval not applicable.
Since \emph{BM25}, \emph{Contriever}, and \textsc{D-ACR} retrieve over the dialogue independently of the backbone LLM, their \textbf{N}, \textbf{H}, and \textbf{R} are identical across backbones; the remaining methods construct their memory with the backbone LLM, so their retrieval statistics vary by backbone.
$^\dag$ denotes the variant of \texttt{MemoChat} that passes only the memo ($\approx$ segment summary) to the LLM, without the reconstructed raw turns underlying it that the standard \texttt{MemoChat} provides. 
The best score is \textbf{bolded} and the second-best is \underline{underlined}. Paired $t$-tests on the judge scores (Appendix~\ref{app:ttest}) show that \textsc{D-ACR} scores higher than the compared method in 132 of 144 comparisons (4 backbones $\times$ 36 method--benchmark pairs), 102 of them significant ($p{<}0.05$); none of the remaining 12 cases where it scores lower or ties is significant.}
\vspace{-0.2cm}
\label{tab:result}
\end{table*}

\subsubsection{Answer Quality}
\label{subsubsec:result_answer_quality}

\begin{figure*}[t]
    \centering
    \vspace{-0.1cm}
    \includegraphics[width=1.0\linewidth]{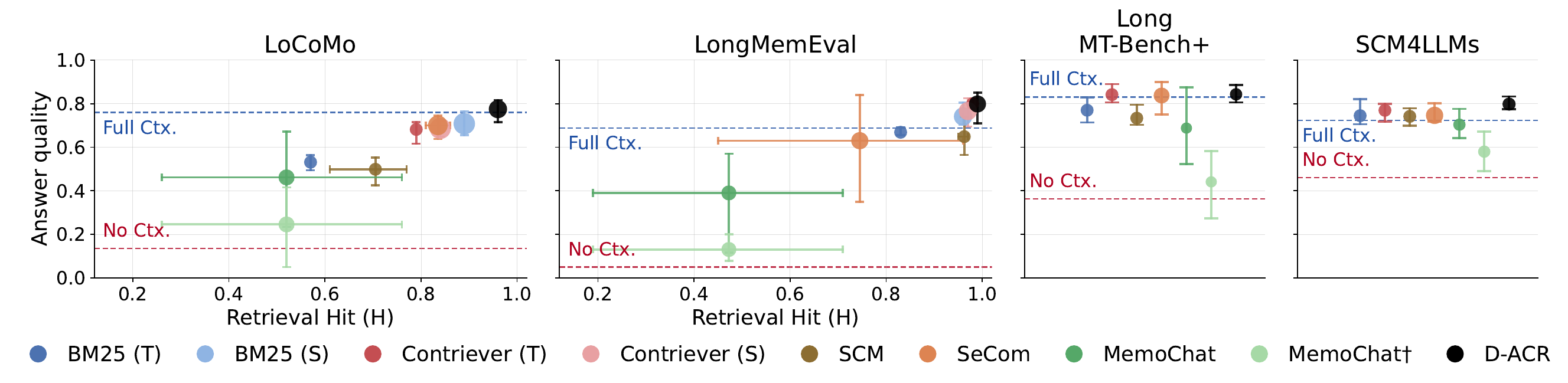}
    \vspace{-0.4cm}
    \caption{Answer quality vs. retrieval effectiveness across four LLMs (GPT-5.4, Claude Sonnet 4.6, Qwen3-30B, Llama-3.3-70B) on four benchmarks. For \texttt{LoCoMo} and \texttt{LongMemEval} (left two panels), the x-axis shows retrieval hit (H); \texttt{Long-MT-Bench+} and \texttt{SCM4LLMs} (right two panels) lack ground-truth retrieval annotations and thus have no comparable hit-rate metric, so methods are shown without a meaningful x-position. For each method, the horizontal and vertical extents of the cross mark the min--max range across the four backbones, and the circle marks the mean of the four backbones; circle area is proportional to the mean retrieved context size N. A method that is both accurate and stable across backbones therefore appears as a small circle near the upper-right corner with short crosshairs, while a long crosshair indicates that the method's retrieval or answer quality is sensitive to the choice of backbone LLM. Dashed lines denote the \emph{No Context} and \emph{Full Context} references, averaged across the four backbones.}
\label{fig:dacr_tradeoff}
\vspace{-0.3cm}
\end{figure*}

Table~\ref{tab:result} shows that D-ACR consistently translates its retrieval advantage into downstream answer quality, and this pattern largely tracks retrieval hit (H), reinforcing that answer quality is bottlenecked by whether the necessary context is retrieved in the first place. D-ACR achieves the best or second-best score on \texttt{LoCoMo} and \texttt{LongMemEval} in nearly every case, while retrieving fewer turns (N) than other strong methods (\emph{BM25}~\textsc{(S)}, \emph{Contriever}~\textsc{(S)}, \texttt{SeCom}). This is especially notable on \texttt{LoCoMo}, a harder retrieval setting than \texttt{LongMemEval}, where even turn-level retrieval attains near-ceiling H: \emph{Contriever}~\textsc{(T)} reaches H=0.98 on \texttt{LongMemEval} but only H=0.79 on \texttt{LoCoMo}, and its answer quality drops accordingly (0.815 versus 0.716). D-ACR, in contrast, sustains high H on \texttt{LoCoMo} (0.96) and its answer quality remains strong on both benchmarks (0.817 and 0.850, respectively). Figure~\ref{fig:dacr_tradeoff} visualizes this trade-off across four backbone LLMs: D-ACR sits near the upper-right corner of each panel with shorter crosshairs than backbone-coupled methods (\texttt{SCM}, \texttt{SeCom}, \texttt{MemoChat}), indicating competitive performance at a fraction of the retrieval size.


Furthermore, methods whose memory construction is coupled to the backbone LLM (\texttt{SCM}, \texttt{SeCom}, \texttt{MemoChat}) show substantially more backbone-dependent variance in performance. This coupling also exposes a shared vulnerability to loss of detail. Since summarization and segmentation are both performed by the backbone LLM, how much detail is retained and where segment boundaries fall vary by backbone, making retrieval success and answer quality dependent on choices the method itself does not control. \texttt{MemoChat}$^\dag$ makes this failure explicit by ablation: passing only the segment summary, without the raw turns it was built from, collapses answer quality precisely, showing the risk of committing to a summary-based memory for detail-sensitive questions. 

D-ACR sidesteps this trade-off as it identifies query-conditioned segments over dialogue turns at query time, without any offline construction pipeline and without coupling retrieval to the backbone LLM, preserving the same fine-grained detail and stable performance regardless of which LLM is used. Notably, retrieval can outperform \emph{Full Context}. Since our backbones ingest the entire history, \emph{Full Context} bounds the evidence available (H and R are 1.00 by construction), not the quality of its answer. D-ACR nonetheless matches or exceeds it in 13 of the 16 settings (four benchmarks $\times$ four backbones) while supplying only 12–19\% of the turns. More context is not more usable evidence. 


\section{Analysis}
Unlike offline segmentation and session-level retrieval, D-ACR adapts its segment boundaries to the current query rather than fixing them at indexing time. This helps in two complementary ways, widening or narrowing the retrieved span as the query demands (Appendix~\ref{app:exp}).

\vspace{0.15cm}
\noindent \textbf{Cross-boundary merging (\ref{app:merge}). $\:$}
Fixed offline boundaries can split evidence that belongs to a single query. For the \texttt{LoCoMo} query \textit{``When did Caroline go to a pride parade?''} evidence spans three \texttt{SeCom} segments [turn-pair 69--108]; \texttt{SeCom}'s top-ranked segment misses some evidence, as offline boundaries split pride-parade utterances into several separate units. In contrast, D-ACR detects sustained relevance across the boundaries and returns a top-1 segment~[75--114] covering all evidence turns. Similarly, in \texttt{LongMemEval}, evidence for \textit{total bike-related expense} split across two consecutive sessions (\$40 lights in Session~9; \$120 helmet in Session~10) is merged into one span~[50--61].

\vspace{0.1cm}
\noindent \textbf{Fine-grained sub-span selection (\ref{app:finegrained}). $\:$}
Offline segments that bundle multiple topics force retrieval to return irrelevant content. In \texttt{LoCoMo}, \texttt{SeCom} segment~4 mixes a grandmother story [30--34] with a counseling discussion [35--40]. D-ACR returns span~[24--34] for a grandma query and span~[35--40] for a counseling query, two non-overlapping sub-spans from the same offline segment. In \texttt{LongMemEval}, a session opening with Australian stock discussion before pivoting to NFL statistics: D-ACR returns only span~[190--196] (NFL), discarding the unrelated opening pairs.

\section{Conclusion}
We presented D-ACR, a query-conditioned retrieval method for long-term conversational memory that identifies dialogue segments on-demand. Across four benchmarks, D-ACR consistently recovers more relevant context with fewer retrieved turns than other strong offline methods, and this retrieval advantage carries over to downstream answer quality, which remains strong across all four backbone LLMs. By decoupling retrieval from the LLM and from fixed offline boundaries, D-ACR offers a simple, model-agnostic path toward scalable long-term conversational memory. Code is released at \url{https://github.com/emorynlp/DyCP}.

\section*{Limitations}
\paragraph*{Scope of evaluation}
Our evaluation is limited to English-language, text-only conversation. Real-world deployments of long-term conversational memory may involve multilingual dialogue or multimodal content (e.g., images or documents shared during conversation) that is not well represented in our experiments. In addition, \textsc{KadaneDial} always returns at least the top-1 span, so D-ACR cannot decide that the history contains no relevant evidence. \texttt{LongMemEval} includes abstention questions, but they have no evidence turns and are therefore excluded from retrieval evaluation, so we do not study this case. Extending D-ACR to these settings is left to future work.

\paragraph*{Retriever dependence}
D-ACR relies on a bi-encoder to score the relevance of past dialogue turns to the current query. Consequently, its retrieval quality is inherently bounded by the encoder's ability to capture query-context relevance. While our retriever comparison shows consistent relative gains across four widely-used off-the-shelf bi-encoders (Appendix \ref{appendix:retrieval}), we did not explore domain- or dataset-specific fine-tuning of the encoder. Dialogue distributions that differ substantially from those in our benchmarks may benefit from a model fine-tuned on in-domain data.

\paragraph*{Storage and scaling}
Although D-ACR removes the need for offline memory construction, it still requires the dialogue history to be embedded and indexed in advance, in addition to the raw dialogue text that is typically already stored. For conversations spanning months or years, this embedding index grows with history length, and while no LLM calls are needed to produce it, retrieving over a large-scale index efficiently becomes its own systems challenge. As with any embedding-based retrieval system, this challenge could in principle be mitigated using standard techniques from efficient vector storage and retrieval systems, but we do not extensively explore such large-scale indexing strategies in this work; integrating D-ACR with this infrastructure is an important direction for deployment at scale.

\paragraph*{Hyperparameter tuning} D-ACR introduces two hyperparameters, the gain threshold $\tau$ and the stopping threshold $\theta$, which control how \textsc{KadaneDial} identifies and terminates span selection. We fix a single configuration across all four benchmarks and validate this choice with a grid ablation (Figure~\ref{fig:hyperparameter_ablation}), which reveals a broad region of stable recall around the default rather than a narrow optimum. We did not, however, tune these thresholds per dataset, and the ablation covers only the two benchmarks that provide retrieval annotations. Whether the same configuration remains near-optimal for dialogue distributions substantially different from those studied here, other languages, domains, or session granularities, is therefore untested. Adapting the thresholds per domain, or deriving them from the observed score distribution rather than fixing them as constants, could yield further gains and is left to future work.

\section*{Use of AI Assistants}
We used AI assistants for language editing and polishing of the text.

\bibliography{custom}

\clearpage
\appendix
\section{Appendix}
\label{sec:appendix}
\subsection{Growth of Context Windows}
\label{growth_llm_context}
\begin{figure}[h!]
    \centering
    \includegraphics[width=1.0\linewidth]{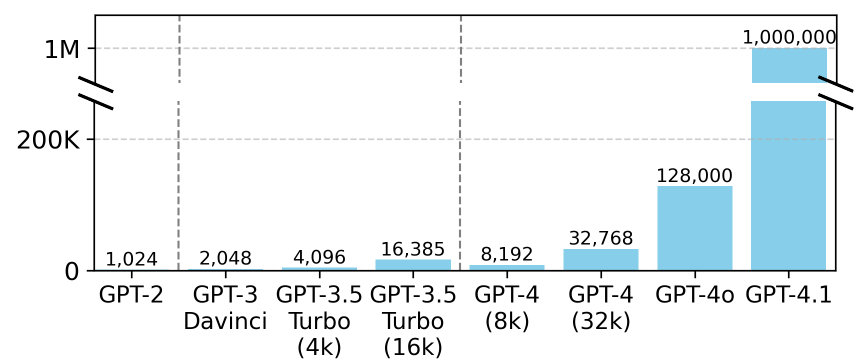}
    \caption{Input context limits (in tokens) of GPT APIs, ranging from GPT-2 
to GPT-4.1. Recent GPT-5 models share the same 1M token limit.}
\label{fig:gpt_context_limit}
\end{figure}

Modern LLMs have steadily expanded their context limits over successive generations. As shown in Figure~\ref{fig:gpt_context_limit}, GPT models have grown from about 1K tokens in GPT-2 to 1M tokens in GPT-4.1, and recent GPT-5 models maintain the same limit. KV caching\footnote{KV caching (Key-Value caching) stores intermediate attention states to avoid recomputation across past turns.} further reduces the cost of reusing past context. Still, caching months or years of accumulated dialogue in full is impractical, and long histories are not always used effectively even when they fit. Selecting which parts of a dialogue to supply therefore remains useful in practice, which is what we address in this work.

\subsection{LLM-as-a-judge}
\label{appendix:llm-as-a-judge}
To score a final response generated by AI assistant conditioned on the dialogue context provided, we use an LLM judge (GPT-5.5) to assign a score from 0 to 1 based on how well the model response answers the user question. The full evaluation prompt is illustrated in Figure \ref{fig:prompt_gpt4score}. 

\begin{figure}[h!]
    \small
    \begin{tcolorbox}[width=\linewidth, colback=white, colframe=black, title=\textsc{Evaluation Prompt}]
    
    Evaluate whether the Model Response accurately answers the User Question, using the Gold Response as a reference. \\

    \vspace{-0.1cm}
    User Question: \\
    \textcolor{gray}{\{\{ current\_user\_question \}\}} \\

    \vspace{-0.1cm}
    Gold Response: \\
    \textcolor{gray}{\{\{ gold\_response \}\}} \\

    \vspace{-0.1cm}
    Model Response: \\
    \textcolor{gray}{\{\{ model\_response \}\}} \\

    \vspace{-0.1cm}
    Assign one of the following scores:
    \vspace{-0.2cm}
    \begin{itemize}
    \setlength\itemsep{-0.1cm}
        \item \textbf{1}: The Model Response is correct and fully answers the User Question.
        \item \textbf{0.5}: The Model Response is partially correct, but incomplete or contains minor inaccuracies.
        \item \textbf{0}: The Model Response is incorrect, does not answer the question, or contradicts the Gold Response.
    \end{itemize}

    \vspace{-0.1cm}
    Return your evaluation in JSON format with the following fields:
\begin{verbatim}
{
  "score": 1 | 0.5 | 0,
  "reason": "One-sentence explanation."
}
\end{verbatim}

    \end{tcolorbox}
\vspace{-0.1cm}
\caption{Evaluation prompt used by the LLM judge to score the model response.}
\label{fig:prompt_gpt4score}
\end{figure}

\subsubsection{Judge reliability}
\label{app:second-judge}
Since \texttt{Long-MT-Bench+} and \texttt{SCM4LLMs} have no retrieval labels, their answer quality relies solely on the LLM judge. To assess its reliability, we re-score the same model responses on these two benchmarks with Claude Sonnet 5 as a second judge, using the same prompt. The two judges' scores are strongly correlated (Pearson $r{=}0.911$, $p{<}0.001$; $r{=}0.905$ on \texttt{Long-MT-Bench+} and $r{=}0.935$ on \texttt{SCM4LLMs}). Table~\ref{tab:judge-agreement} shows that when the primary judge assigns 0 or 1, the second judge gives the same score in 98\% and 94\% of cases, respectively, and almost all disagreements are one step (0.5) away.

\begin{table}[h]
\centering\small
\begin{tabular}{l|ccc}
\toprule
GPT-5.5 \textbackslash\ Claude & 0 & 0.5 & 1 \\
\midrule
0   & 98\% & 2\%  & 0\%  \\
0.5 & 15\% & 71\% & 14\% \\
1   & 0\%  & 6\%  & 94\% \\
\bottomrule
\end{tabular}
\caption{Agreement between the primary judge (GPT-5.5, rows) and the second judge (Claude Sonnet 5, columns). Each row shows the distribution of the second judge's scores among responses the primary judge scored as indicated.}
\label{tab:judge-agreement}
\end{table}

\subsection{Experimental Details}
\label{appendix:exp_detail}

\paragraph{D-ACR}
D-ACR dynamically identifies multiple relevant segments given a query, without requiring any dialogue preprocessing. We set the gain threshold $\tau$ to 0.6 and the stopping threshold $\theta$ to 1.0 as hyperparameters of \textsc{KadaneDial}. These values were chosen based on preliminary qualitative inspection of retrieved context spans and were found to produce stable pruning behavior. Because the relevance scores are z-score normalized before span selection, the thresholds operate on a standardized scale. As a result, D-ACR is not overly sensitive to the specific numerical choices of $\tau$ and $\theta$, and we therefore use the same configuration across all datasets (Figure \ref{fig:hyperparameter_ablation}). Notably, D-ACR determines the number of retrieved spans dynamically per query via its algorithm, rather than relying on a fixed top-k.

\paragraph{SCM}
We implement \texttt{SCM} following the original paper~\cite{10.1007/978-981-95-4158-4_12}: an LLM pre-summarizes each turn-pair, and at query time a dense retriever selects relevant summaries to use as context. We retrieve the top-10 summaries for downstream answer generation.

\paragraph{SeCom}
We implement \texttt{SeCom} following the original paper~\cite{pan2025secom}: an LLM first segments the full dialogue history, and each segment is lightly compressed using LLMLingua-2~\cite{pan-etal-2024-llmlingua}. At query time, a dense retriever selects relevant compressed segments as context. We retrieve the top-10 segments for downstream answer generation.

\paragraph{MemoChat}
We implement \texttt{MemoChat} following the original paper~\cite{lu2023memochattuningllmsuse}: an LLM segments the dialogue history and summarizes each segment into a structured memo, and at query time the LLM reviews all memos and selects those it deems relevant as context. Same as D-ACR, the number of retrieved memos is determined by the LLM rather than a fixed $k$. \texttt{MemoChat} provides both the selected memos and the raw dialogue turns from which they were generated as context. To examine how much context is lost through summarization, we additionally evaluate a variant (\texttt{MemoChat}$^\dag$) that provides only the memos as context, without the underlying raw turns.

\vspace{0.2cm}
\noindent For all methods requiring LLM-based dialogue segmentation (\texttt{SeCom} and \texttt{MemoChat}), malformed or unparsable LLM outputs were retried up to five times. Dialogues for which segmentation still failed after five attempts were excluded from the evaluation of the respective method.\footnote{Number of excluded \texttt{LongMemEval} dialogues out of 100: \texttt{SeCom}, 52 (Qwen3) and 3 (Llama); \texttt{MemoChat}, 23 (both).} All experiments with API-based LLMs (GPT-5.4, Claude Sonnet 4.6) were conducted using a single NVIDIA RTX A6000 GPU to run the retrieval models, while experiments involving open-source LLMs (Qwen3-30B, Llama 3.3 70B) were run locally on eight NVIDIA RTX A6000 GPUs.

\subsection{Significance Tests}
\label{app:ttest}
Table~\ref{tab:result} compares \textsc{D-ACR} with every other method on answer quality (LLM-judge score) across four backbones and four benchmarks. To check whether these differences are statistically reliable, we compare the per-query judge scores of \textsc{D-ACR} against those of each other method with a paired $t$-test (144 comparisons in total: 4 backbones $\times$ (10 + 10 + 8 + 8) comparisons per backbone for \texttt{LoCoMo}, \texttt{LongMemEval}, \texttt{Long-MT-Bench+}, and \texttt{SCM4LLMs}, respectively; the latter two exclude the session-level baselines). Table~\ref{tab:ttest} summarizes the outcomes. \textsc{D-ACR} outperforms the compared method in 132 of 144 cases, with 102 significant differences. The 10 cases where it scores lower and the 2 ties are all non-significant.

\begin{table}[h]
\centering\small
\begin{tabular}{l|ccc}
\toprule
& \textsc{D-ACR}\,$\uparrow$ & \textsc{D-ACR}\,$\downarrow$ & Tied \\
\midrule
Significant ($p{<}0.05$) & 102 & 0  & 0 \\
Not significant          & 30  & 10 & 2 \\
\bottomrule
\end{tabular}
\caption{Paired $t$-test of \textsc{D-ACR} against every other method, backbone, and benchmark on the LLM-judge score (144 comparisons).}
\label{tab:ttest}
\end{table}


\begin{table*}[h!]
\small
\resizebox{\textwidth}{!}{%
\begin{tabular}{c|c|rrrr|rrrr|rrrr}
\toprule
\textbf{Method} & \textbf{Retriever} & \multicolumn{1}{c}{\textbf{H@1}} & \multicolumn{1}{c}{\textbf{H@3}} & \multicolumn{1}{c}{\textbf{H@5}} & \multicolumn{1}{c|}{\textbf{H}} & \multicolumn{1}{c}{\textbf{R@1}} & \multicolumn{1}{c}{\textbf{R@3}} & \multicolumn{1}{c}{\textbf{R@5}} & \multicolumn{1}{c|}{\textbf{R}} & \multicolumn{1}{c}{\textbf{P@1}} & \multicolumn{1}{c}{\textbf{P@3}} & \multicolumn{1}{c}{\textbf{P@5}} & \multicolumn{1}{c}{\textbf{P}} \\
\midrule

\multirow{4}{*}{\texttt{SCM}}
  & facebook/contriever & 0.276 & 0.448 & 0.532 & 0.688 & 0.234 & 0.386 & 0.468 & 0.597 & 0.276 & 0.163 & 0.120 & 0.079 \\
  & facebook/contriever-msmarco & \textbf{0.356} & \textbf{0.586} & \textbf{0.678} & \textbf{0.772} & \textbf{0.310} & \textbf{0.504} & \textbf{0.593} & \textbf{0.683} & \textbf{0.356} & \textbf{0.212} & \textbf{0.154} & \textbf{0.093} \\
  & BAAI/bge-base-en & 0.322 & 0.489 & 0.601 & 0.706 & 0.278 & 0.428 & 0.528 & 0.619 & 0.322 & 0.179 & 0.135 & 0.083 \\
  & BAAI/bge-base-en-v1.5 & 0.345 & 0.552 & 0.660 & 0.770 & 0.292 & 0.480 & 0.574 & 0.679 & 0.345 & 0.203 & 0.150 & 0.091 \\

\midrule

\multirow{4}{*}{\texttt{SeCom}}
  & facebook/contriever & 0.376 & 0.591 & 0.678 & 0.824 & 0.317 & 0.516 & 0.600 & 0.748 & 0.376 & 0.213 & 0.152 & 0.099 \\
  & facebook/contriever-msmarco & \textbf{0.434} & \textbf{0.647} & \textbf{0.734} & \textbf{0.841} & \textbf{0.372} & \textbf{0.569} & \textbf{0.658} & \textbf{0.777} & \textbf{0.434} & 0.231 & \textbf{0.169} & \textbf{0.103} \\
  & BAAI/bge-base-en & 0.402 & 0.599 & 0.714 & 0.808 & 0.327 & 0.522 & 0.638 & 0.745 & 0.402 & 0.220 & 0.167 & 0.100 \\
  & BAAI/bge-base-en-v1.5 & 0.409 & 0.639 & 0.711 & 0.831 & 0.336 & 0.565 & 0.640 & 0.764 & 0.409 & \textbf{0.239} & 0.167 & 0.102 \\

\midrule

\multirow{4}{*}{D-ACR}
  & facebook/contriever & 0.504 & 0.775 & 0.870 & 0.957 & 0.451 & 0.698 & 0.802 & 0.908 & 0.504 & 0.276 & 0.198 & \textbf{0.103} \\
  & facebook/contriever-msmarco & \textbf{0.522} & \textbf{0.808} & \textbf{0.895} & \textbf{0.964} & \textbf{0.468} & \textbf{0.744} & \textbf{0.825} & \textbf{0.916} & \textbf{0.522} & \textbf{0.295} & \textbf{0.203} & \textbf{0.103} \\
  & BAAI/bge-base-en & 0.450 & 0.752 & 0.857 & 0.946 & 0.389 & 0.677 & 0.784 & 0.903 & 0.450 & 0.271 & 0.193 & 0.097 \\
  & BAAI/bge-base-en-v1.5 & 0.481 & 0.775 & 0.867 & 0.949 & 0.415 & 0.701 & 0.795 & 0.910 & 0.481 & 0.283 & 0.198 & 0.101 \\

\bottomrule
\end{tabular}%
}
\caption{
Retrieval performance on the \texttt{LoCoMo} benchmark for \texttt{SCM}, \texttt{SeCom}, and D-ACR, each paired with four bi-encoder retrievers: \texttt{facebook/contriever}, \texttt{facebook/contriever-msmarco}, \texttt{BAAI/bge-base-en}, and \texttt{BAAI/bge-base-en-v1.5}. We report Hit@k (H@k), Recall@k (R@k), and Precision@k (P@k) for $\text{k}=1,3,5$, along with metrics computed over the full set of retrieved results (H, R, P). The best score per method is \textbf{bolded}.
}
\vspace{0.2cm}
\label{tab:result_locomo_retrieval_by_method}
\end{table*}

\begin{table*}[t]
\centering
\small
\resizebox{\textwidth}{!}{%
\begin{tabular}{ll|cccc|cccc|cccc||cccc}
\toprule
& \textbf{Method} & H@1 & H@3 & H@5 & H & R@1 & R@3 & R@5 & R & P@1 & P@3 & P@5 & P & N@1 & N@3 & N@5 & N \\
\midrule
\multirow{5}{*}{\rotatebox{90}{\texttt{LoCoMo}}}
& \emph{BM25} (T)       & 0.28 & 0.44 & 0.50 & 0.58 & 0.26 & 0.39 & 0.45 & 0.51 & 0.28 & 0.15 & 0.11 & 0.06 &   2 &   6 &  10 &  20 \\
& \emph{BM25} (S)       & \uline{0.50} & \uline{0.70} & \uline{0.78} & \uline{0.87} & \uline{0.46} & \uline{0.64} & \uline{0.71} & \uline{0.82} & \uline{0.50} & \uline{0.25} & \uline{0.17} & \textbf{0.10} &  23 &  70 & 117 & 233 \\
& \emph{Contriever} (T) & 0.41 & 0.64 & 0.71 & 0.80 & 0.35 & 0.57 & 0.64 & 0.73 & 0.41 & 0.23 & 0.16 & \textbf{0.10} &   2 &   6 &  10 &  20 \\
& \emph{Contriever} (S) & 0.44 & 0.62 & 0.69 & 0.81 & 0.39 & 0.55 & 0.63 & 0.75 & 0.44 & 0.22 & 0.16 & \textbf{0.10} &  22 &  65 & 108 & 215 \\
& \textsc{D-ACR}        & \textbf{0.55} & \textbf{0.82} & \textbf{0.89} & \textbf{0.96} & \textbf{0.50} & \textbf{0.75} & \textbf{0.83} & \textbf{0.92} & \textbf{0.55} & \textbf{0.30} & \textbf{0.20} & \textbf{0.10} &  24 &  51 &  70 & 112 \\
\midrule
\multirow{5}{*}{\rotatebox{90}{\texttt{LongMemEval}}}
& \emph{BM25} (T)       & 0.43 & 0.63 & 0.68 & 0.75 & 0.29 & 0.50 & 0.57 & 0.64 & 0.43 & 0.27 & 0.19 & 0.11 &   2 &   6 &  10 &  20 \\
& \emph{BM25} (S)       & 0.76 & 0.88 & 0.91 & 0.95 & \uline{0.50} & 0.79 & 0.85 & 0.91 & 0.76 & 0.45 & 0.30 & 0.16 &  11 &  35 &  59 & 116 \\
& \emph{Contriever} (T) & 0.56 & 0.82 & 0.89 & 0.94 & 0.38 & 0.64 & 0.76 & 0.88 & 0.56 & 0.36 & 0.26 & 0.16 &   2 &   6 &  10 &  20 \\
& \emph{Contriever} (S) & \uline{0.77} & \uline{0.90} & \uline{0.93} & \uline{0.97} & \uline{0.50} & \uline{0.82} & \uline{0.89} & \uline{0.95} & \uline{0.77} & \uline{0.48} & \textbf{0.32} & \uline{0.17} &  11 &  34 &  55 & 109 \\
& \textsc{D-ACR}        & \textbf{0.85} & \textbf{0.96} & \textbf{0.98} & \textbf{0.99} & \textbf{0.59} & \textbf{0.91} & \textbf{0.96} & \textbf{0.98} & \textbf{0.85} & \textbf{0.50} & \textbf{0.32} & \textbf{0.30} &  22 &  49 &  65 &  75 \\
\bottomrule
\end{tabular}%
}
\caption{
Retrieval accuracy on the full \texttt{LoCoMo} (1,986 queries) and \texttt{LongMemEval} (500 conversations) test sets, evaluated without the query/conversation sampling used in Table~\ref{tab:retrieval_result}. We report Hit@k (H@k), Recall@k (R@k), and Precision@k (P@k) for $\text{k}=1,3,5$, along with metrics computed over the full set of retrieved results (H, R, P), and N@k, the average number of dialogue turns covered by the top-$k$ results. \textsc{(T)} and \textsc{(S)} denote turn-pair-level and session-level retrieval units, respectively. \texttt{SCM}, \texttt{SeCom}, and \texttt{MemoChat} are omitted, as their offline memory construction depends on the backbone LLM. The best score per benchmark is \textbf{bolded} and the second-best is \underline{underlined}. Results closely match the sampled evaluation in Table~\ref{tab:retrieval_result}, confirming that the sampled subset is representative of the full benchmark.
}
\label{tab:retrieval_result_all}
\end{table*}

\subsection{Retriever Selection}
\label{appendix:retrieval}
Table~\ref{tab:result_locomo_retrieval_by_method} compares retrieval performance on \texttt{LoCoMo} when \texttt{SCM}, \texttt{SeCom}, and D-ACR are each paired with four bi-encoder retrievers. Across all three methods, \texttt{facebook/contriever-msmarco} consistently achieves the best performance on nearly every metric, outperforming its base \texttt{contriever} counterpart (e.g., for D-ACR, H improves from 0.957 to 0.964 and R from 0.908 to 0.916) and edging out both \texttt{BGE} variants as well. Notably, the relative ordering of methods (D-ACR $>$ \texttt{SeCom} $>$ \texttt{SCM}) is preserved regardless of retriever choice, indicating that D-ACR's improvement stems from its query-conditioned segmentation rather than the underlying retriever. Based on these results, we adopt \texttt{facebook/contriever-msmarco} as the retriever for all bi-encoder-based methods in our main experiments, ensuring a fair comparison under a shared, strong retrieval backbone.

\subsection{Retrieval Accuracy on Full Benchmarks}
\label{appendix:retrieval_full}

Table~\ref{tab:retrieval_result_all} reports retrieval accuracy on the full \texttt{LoCoMo} (1,986 queries) and \texttt{LongMemEval} (500 conversations) test sets, without the sampling used for the main retrieval results in Table~\ref{tab:retrieval_result} to control LLM API costs. Because \emph{BM25}, \emph{Contriever}, and D-ACR require no LLM calls for memory construction or retrieval, they can be evaluated on the full benchmarks directly; \texttt{SCM}, \texttt{SeCom}, and \texttt{MemoChat} are excluded here since their offline memory construction depends on the backbone LLM, which is precisely the factor we controlled for via sampling in the main results. D-ACR remains the strongest method on both benchmarks, achieving H=0.96 and R=0.92 on \texttt{LoCoMo} and H=0.99 and R=0.98 on \texttt{LongMemEval}, closely matching the corresponding sampled results (H=0.96/R=0.92 and H=0.99/R=0.99, respectively). This consistency confirms that the sampled evaluation set used in Table~\ref{tab:retrieval_result} is representative of the full benchmark, and that D-ACR's gains do not depend on the particular subset of queries or conversations selected. As in the sampled setting, D-ACR achieves these gains while retrieving substantially fewer turns on average (N=112 on \texttt{LoCoMo}, N=75 on \texttt{LongMemEval}) than session-level \emph{BM25} or \emph{Contriever} (N=233/215 on \texttt{LoCoMo}, N=116/109 on \texttt{LongMemEval}), reaffirming that query-conditioned segmentation improves both retrieval accuracy and context efficiency at scale.

\subsection{Recall vs. Precision}
\label{subsec:recall_precision}
\begin{figure}[h!]
    \centering
    \includegraphics[width=1.0\linewidth]{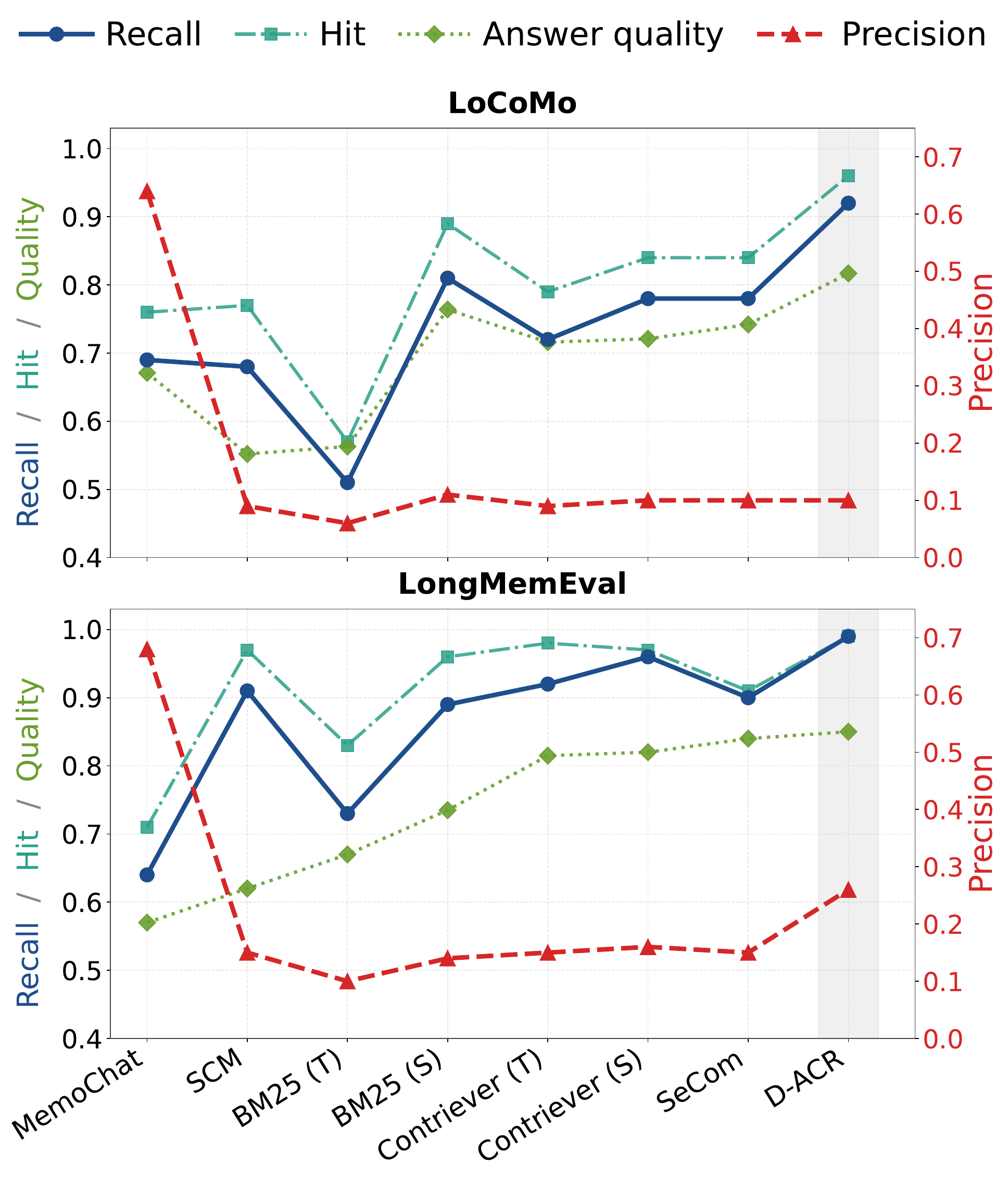}
    \vspace{-0.3cm}
    \caption{Retrieval recall, Hit, Precision, and downstream answer quality across methods on \texttt{LoCoMo} and \texttt{LongMemEval}. Methods are shown in a fixed order shared across both panels. Recall, Hit, and answer quality (left axis) rise together, while Precision (right axis) does not track this trend, reflecting the recall–precision tradeoff in dialogue retrieval.}
\label{fig:recall_precision}
\vspace{-0.2cm}
\end{figure}

Figure~\ref{fig:recall_precision} breaks down retrieval recall, hit, precision, and downstream answer quality for each method on \texttt{LoCoMo} and \texttt{LongMemEval}. Across both benchmarks, Recall and hit track answer quality closely: methods with higher recall/hit consistently achieve higher judge scores (Pearson $r{=}0.82$ and $r{=}0.76$ with answer quality, respectively, pooling both benchmarks), while Precision shows no such relationship ($r{=}{-}0.24$). This indicates that answer quality in long-term conversational memory is bottlenecked primarily by whether the necessary evidence is retrieved at all, rather than by how much irrelevant content accompanies it. \texttt{MemoChat} illustrates this most clearly. Despite attaining by far the highest Precision of all methods by committing to only one or two memos per query, its Recall and answer quality remain among the lowest, since its aggressive selection discards evidence the model never has a chance to use. This is not to say precision is irrelevant, retrieving with excessive noise can still dilute the context and increase inference cost, but among the methods compared here, under-retrieval is a substantially larger risk to answer quality than over-retrieval. 

\vspace{-0.2cm}

\subsubsection{Computational Cost Analysis}
\label{para_cost}
As shown in Table~\ref{tab:llm_call}, the compared methods differ in both the number of LLM calls they require and the input scope of each call. We refer to \texttt{SCM}, \texttt{SeCom}, \texttt{MemoChat}, and \textsc{D-ACR} as \emph{memory-level} methods, as they retrieve over constructed memory units rather than native dialogue units (turn, session), and analyze their cost by separating \emph{offline} construction from \emph{online} inference.

\begin{table}[h!]
\centering
\small
\resizebox{1.0\linewidth}{!}{%
\begin{tabular}{c|r|r|r}
\toprule
\multicolumn{1}{c|}{}                  & \multicolumn{1}{c|}{\textbf{Construct}} & \multicolumn{1}{c|}{\textbf{Update}} & \multicolumn{1}{c}{\textbf{Online}} \\ \midrule
\texttt{BM25}         & 0 & 0 & \textit{M}+\textit{Q} $\times$ 1 \\ \midrule
\texttt{Contriever}         & 0 & 0 & \textit{M}+\textit{Q} $\times$ 1 \\  \midrule
\texttt{SCM}     & \textit{T} $\times$ ($n{-}1$) & \textit{T} $\times$ 1 & \textit{Q} $\times$ 1 \\
                      &                  &            & \textit{M}+\textit{Q} $\times$ 1 \\ \midrule
\texttt{MemoChat}     & \textit{AT} $\times$ 1 & \textit{AT} $\times$ 1 & \textit{M}$'$+\textit{Q} $\times$ 1 \\
                      &                  &            & \textit{M}+\textit{Q} $\times$ 1 \\ \midrule
\texttt{SeCom}        & \textit{AT} $\times$ 1 & \textit{AT} $\times$ 1 & \textit{M}+\textit{Q} $\times$ 1 \\ \midrule
\textsc{D-ACR}         & 0 & 0 & \textit{M}+\textit{Q} $\times$ 1 \\ 
\bottomrule
\end{tabular}%
}
\caption{
LLM call requirements for each method.
\textbf{Construct} denotes the one-time memory construction over the existing dialogue history, before any test query is evaluated.
\textbf{Update} denotes the incremental calls needed to fold a newly completed turn into memory; these run in the background and do not affect user-facing latency.
\textbf{Online} denotes the per-query calls executed during inference.
Each call is annotated by its input scope:
\textit{AT} = all previous turns,
\textit{T} = one turn-pair,
\textit{M}$'$ = memory candidates,
\textit{M} = retrieved memory or dialogue turns,
\textit{Q} = test query; ``$\times k$'' denotes the number of such calls, and $n{-}1$ is the number of turn-pairs in the history.
\textsc{D-ACR} requires no LLM call outside inference, where it matches the cheapest baselines.
}
\vspace{-0.2cm}
\label{tab:llm_call}
\end{table}

\vspace{0.2cm}
\noindent \textbf{Offline construction cost.} $\:$ Offline stages incur substantially different costs depending on how each method scopes its input. \texttt{SCM} summarizes at the turn-pair level: each call takes a single turn-pair as input (\textit{T}$\times$1), repeated once per turn-pair ($n{-}1$ calls in total). In contrast, \texttt{MemoChat} and \texttt{SeCom} operate over the full dialogue history at once, requiring a single call that takes all previous turns (\textit{AT}) as input. In effect, all three require offline processing over an input scope comparable to the full dialogue length, whether through repeated turn-pair calls or a single full-history call. \textsc{D-ACR} is the only memory-level method that incurs zero LLM calls at this stage: it constructs segments on-demand and needs only a one-time encoder pass over the history, which is negligible relative to a single LLM call.

\vspace{0.2cm}
\noindent \textbf{Online inference cost.} $\:$ At inference, \texttt{SeCom} and \textsc{D-ACR} each require a single memory-and-query (\textit{M}+\textit{Q}) call per user query, matching the turn- and session-level retrieval baselines. The other two memory-level methods add LLM calls before generation: \texttt{SCM} first issues a control call (\textit{Q}) to decide whether retrieval is needed, while \texttt{MemoChat} reviews all memo candidates (\textit{M}$'$) to select which to use. These extra calls sit on the critical path and directly increase user-facing latency.

\vspace{0.1cm}
\subsection{Qualitative Examples}
\label{app:exp}

\subsubsection{Cross-Boundary Merging}
\label{app:merge}

\vspace{0.3cm}

\textsc{\textbf{\S~Ex 1.} LoCoMo (From Conv. \#~0)}

\noindent \hrulefill
\vspace{-0.2cm}

\begin{description}
  \item[Query] When did Caroline go to a pride parade during the summer?
  \item[Gold] The week before 3 July 2023.
\end{description}

\vspace{-0.1cm}
\noindent \texttt{> SeCom $\:$} It partitions the dialogue into disjoint segments, placing the pride-parade discussion across three separate units: Segment~6 (turns~69--85), Segment~7 (turns~86--88) and Segment~8 (turns~89--108). Segment~8 was successfully retrieved as top-1, but earlier context, Segment-6 which contains complementary context, is missed.

\vspace{0.2cm}
\noindent \texttt{> D-ACR $\:$} It identifies a top-1 segment spanning turns~75--114, which bridges the segment boundary conditioned on the query. Because the pride-parade topic remains coherent across this wider span, the relevance signal is preserved end-to-end:
\begin{quote}\small
  \textbf{77} \textit{``One special memory for me was this pride parade I went ...''} \\
  \textbf{92} \textit{``attended a pride event in the nearby city''} \\
  \textbf{101} \textit{``was at the pride parade!''} \\
  \textbf{111} \textit{``the parade we attended together''}
\end{quote}

\vspace{0.3cm}
\noindent \textsc{\textbf{\S~Ex 2.} LongMemEval (From Conv. \#~76)}

\noindent \hrulefill
\vspace{-0.2cm}

\begin{description}
  \item[Query] How much total money have I spent on bike-related expenses since this year?
  \item[Gold] \$185.
\end{description}

\vspace{-0.1cm}
\noindent \texttt{> Sessions $\:$} Evidence is spread across sessions 0, 9, 10, and 46. Two evidences sit in consecutive sessions (9, 10):
\begin{quote}\small
  \textbf{Session~9, turn~53} \textit{``new set of bike lights installed, which were \$40''} \\
\textbf{Session~10, turn~59} \textit{``bought my Bell Zephyr helmet for \$120''}
\end{quote}

\vspace{0.1cm}
\noindent \texttt{> D-ACR $\:$} It successfully identifies a segment [turns~50--61] that merges Sessions~9 and~10 into one contiguous unit, since query relevance remains elevated throughout, both sessions discuss bike-related purchases.


\subsubsection{Fine-Grained Sub-Span Selection}
\label{app:finegrained}

\vspace{0.3cm}
\textsc{\textbf{\S~Ex 3.} LoCoMo (From Conv. \#~0)}

\noindent \hrulefill

\vspace{0.1cm}

\noindent SeCom segment~4 [turns~30--45] contains two unrelated topics:
a grandmother story (turns~30--34) and a counseling career discussion (turns~35--40).

\begin{description}
  \item[Query] What country is Caroline's grandma from?
  \item[Gold] Sweden.
\end{description}

\noindent \texttt{> SeCom $\:$} It retrieves segment~4 as top-1 correctly, but returns all 16 turn-pairs, including the unrelated counseling content.

\vspace{0.2cm}
\noindent \texttt{> D-ACR $\:$} It identifies a narrower segment [turns~24--34], covering Caroline's family and origins discussion, including the grandmother story, while excluding the counseling turns (35--40).
\begin{quote}\small
  \textbf{29} Love the necklace, any special meaning to it? \\
  \textbf{30} a gift from my grandma in my home country, Sweden. She gave it to me when I was young, and it stands for love, faith and strength.
\end{quote}

\vspace{0.5cm}
\noindent The same offline segment produces two non-overlapping D-ACR segments depending on the query, demonstrating that D-ACR's segmentation is query-conditioned rather than fixed at indexing time. In the counseling query below:

\begin{description}
  \item[Query] What counseling services is Caroline interested in?
  \item[Gold] Working with trans people.
\end{description}

\noindent \texttt{> SeCom $\:$} It retrieves segment~0 [turns~0--5] as top-1, missing segment~4 entirely, whose mixed topics (grandmother story + counseling) likely dilute its relevance score for this query.

\vspace{0.2cm}
\noindent \texttt{> D-ACR $\:$} It identifies the counseling segment [turns~35--40], which includes the key evidence \textit{``working with trans people, helping them accept themselves''} (turn~36), while excluding the grandmother story.
\begin{quote}\small
  \textbf{35} What kind of counseling services do you want to pursue? \\
  \textbf{36} I'm thinking of working with trans people, helping them accept themselves and supporting their mental health.
\end{quote}

\vspace{0.7cm}
\noindent \textsc{\textbf{\S~Ex 4.} LongMemEval (From Conv. \#~487)}

\noindent \hrulefill
\vspace{-0.2cm}

\begin{description}
  \item[Query] How many times did the Chiefs play the Jaguars at Arrowhead Stadium?
  \item[Gold] 12 times.
\end{description}

\noindent \texttt{> Session~37 $\:$} Turns~187--196 (10 pairs). The session begins off-topic:
\begin{quote}\small
  \textbf{187} Australian stock forum (hotcopper.com.au) \\
  \textbf{188} Most-discussed stock codes in 2020 \\
  \textbf{189} Negatively vs.\ positively geared property in Australia
\end{quote}
\vspace{-0.3cm}
then pivots to NFL at 190 (\textit{``can we focus on NFL historical results?''}).

\vspace{0.2cm}
\noindent \texttt{> Session-level retrieval $\:$} It returns all 10 pairs as top-1, including off-topic opening pairs.

\vspace{0.2cm}
\noindent \texttt{> D-ACR $\:$} It retrieves segment [190--196] (7 turn-pairs) as top-1. Relevance drops sharply at p187--189 (${\leq}0.27$) vs.\ p190--196 (${\geq}0.44$); \textsc{KadaneDial} starts the span at the topic pivot. Off-topic pairs excluded.

\end{document}